# The semantics of grammatical features as an indicator of students’ performance in Critical Online Reasoning tasks in economics

Walter Bisang (Johannes Gutenberg University Mainz), Alexander Mehler (Goethe University Frankfurt), Patryk Czerwinski (Johannes Gutenberg University Mainz), Maxim Konca (Goethe University Frankfurt), Jeremias Graf (Johannes Gutenberg University Mainz)

*Abstract:* Linguistic features play a significant role in models of text comprehension and multiple text comprehension. This study takes a novel perspective on linguistic features by specifically focusing on selected semantic grammatical features whose functions are directly related to the skills required in scenarios of online reasoning by students. Students need to evaluate the truth and credibility of online information and synthesize or reconcile information obtained from different sources. Evaluating information can be facilitated by the use of features from the semantic domains of modality (the truth status or necessity of a proposition), irrealis/mood (its reality status or hypotheticality) and evidentiality (indicating its direct or indirect source). Synthesizing or reconciling information can be associated with the use of conjunctions (e.g. *if, because*) for establishing semantic relations between individual clauses and weighing them against each other.

The data are from scenario-based tasks. Undergraduate students were asked to write responses of about 200 words on the basis of unrestricted internet search. A sample of 100 responses from a domain-specific task in economics was analyzed qualitatively and quantitatively. The study examined correlations between the scores assigned to students’ task responses with the use of individual grammatical features from the selected semantic domains. The main results are: First, the quantitative analysis showed significant correlations that highlight the potential of the linguistic modeling of these features for assessing students’ critical reasoning skills. Second, the qualitative analysis revealed that the scoring cannot be explained solely by frequency of use. It should also be explained by variation in the use of different markers and specific patterns of feature combination when constructing coherent argumentative texts.

## 1. Introduction

The fundamental role of linguistic features in text comprehension and text production is not only obvious but was also prominently incorporated early on into the modeling of these processes. Linguistic features are pivotal to the Construction-Integration Model (Kintsch & van Dijk, 1978; van Dijk & Kintsch, 1983; Kintsch, 1988) and the interaction between the literal semantic level of a text (textbase) and its integration into the reader’s prior knowledge and inferences as the text unfolds (situation model). In computational approaches, linguistic features were operationalized for measuring text processing (McNamara et al., 2014; McNamara et al., 2015; Weiß et al., 2021;

Weiß & Meurers, 2022). While the preceding approaches have focused on the reader, the perspective of metadiscourse (Hyland, 2005a, 2017) is centered on the writer and the linguistic manifestation of their engagement in conveying their point of view to the reader. Finally, linguistic features play an important role in more recent research on differences between human-written and AI-generated texts from an educational perspective (Herbold et al., 2023; Jiang & Hyland, 2025; Clark et al., 2026).

Our study is part of this research line but adopts a more specific perspective that focuses on a particular scenario with its requirements for specific tasks. It is based on the hypothesis investigated by Mehler et al. (2026) in their previous research, which suggests that a distinct set of morpho-syntactic and semantic features in students’ written responses to domain-specific tasks allows predictions on their performance scores. In a scenario of Multiple Text Comprehension (Richter & Maier, 2017; Braasch & Bråten, 2017; Rouet et al., 2017; List & Alexander, 2019, among others), first-year students of economics in Germany had full access to the internet for solving an economic task, producing a written task response of about 200 words (cf. Nagel & Zlatkin-Troitschanskaia, 2025). The hypothesis was tested using an integrated qualitative-quantitative analysis of the response texts. The qualitative part of this analysis was based on a Core Linguistic Model (CLM)[1] with ten features which was computationally operationalized and applied to a larger set using machine learning methods. The computational analysis showed that a model based on these features could partly predict expert ratings of argumentation quality and textual coherence, although predictive performance remained limited. Feature-selection experiments further demonstrated that substantially smaller feature sets could preserve or improve predictive performance while retaining linguistic interpretability (Mehler et al., 2026). Finally, Mehler et al. (2026) also showed that models based on quantitative linguistics (Konca et al., 2021) in general and quantitative syntactic modeling (Mehler et al., 2018) in particular perform on par with or even outperform the Core Linguistic Model, motivating further research into more expressive models.

Based on the findings from Mehler et al. (2026), the present study further limits the number of features in the Core Linguistic Model, focusing on semantic features as they are required in Multiple Text Comprehension for critically assessing the texts consulted and, ultimately, for producing an argumentatively coherent written response. As will be outlined in more detail in Section 2.2, such a task requires the assessment of the credibility and trustworthiness of a text, navigation through different texts of often divergent quality and weighing them in a coherent written response. Such a task is associated with semantic features from three specific grammatical domains concerning the information provided up to the clause level: (i) modality for assessing its truth or necessity, (ii) irrealis/mood and evidentiality for assessing its reality status (realis, irrealis, counterfactual) and the origin of the information (direct vs. indirect evidence, hearsay, etc.), and (iii) conjunctions for assessing the semantic relationships between clauses and weighing the pros and cons of the information they provide.

[1] The ten features are: modality (semantic), irrealis/mood (semantic), conjunctions (semantic), relativizers (semantic and syntactic), impersonals (semantic and syntactic), nominalizations (semantic and syntactic), relative clauses (syntactic), adverbial clauses (syntactic), complement clauses (syntactic), nominalized clauses (syntactic; Mehler et al., 2026, pp. 126–130).

The way in which semantic features such as the above are used is crucial for specifying and structuring arguments even if their use is not fully accessible to the speaker’s consciousness in most cases. As illustrated by the following examples on conditionals, inspired by Geis and Zwicky (1971), the markings and their semantic definitions presuppose a comparatively high degree of fine-grainedness which is seldom discussed in the literature on text comprehension and text production (for details see Sections 2.2 and 2.3). The first example consists of two juxtaposed statements and both of them are in the present tense, which is the unmarked form and thus interpreted as real and true by default.

(1) *You mow the lawn. I give you $10.*

By using a specific conjunction, it is possible to establish a semantic relation between the two clauses. If the first clause is marked by the conjunction *if*, a conditional relationship is expressed:

(2) *If you mow the lawn, I give you $10.*

The two propositions in (2) are again in the unmarked present tense form. Therefore, they are both understood as real. Focusing on the propositional content of the *if*-clause, the propositional content of [*you mow the lawn*] is presented as real within the hypothetical world introduced by the conjunction *if*, with the second clause confirming that its reality applies under the condition stated in the *if*-clause. The example in (2) represents one type of hypothetical conditional called “realis conditional”, which contrasts with the “irrealis conditional” (Hengeveld & Mackenzie, 2008, p. 154), in which the first clause indicates that the proposition is not real:

(3) *If you **mowed** the lawn, I **would** give you $10.*

In the two types represented by (2) and (3), no presupposition concerning the information expressed in the *if*-clauses is expressed. In a third type of conditional, the unreal or counterfactual conditional, the non-factuality of the statements is presupposed (*in fact, you didn’t mow the lawn, as we know*):

(4) *If you **had mowed** the lawn* [presupposition: *you didn’t*]*, I **would have given** you $10.*

In the examples (1) to (4), the grammatical markers with their corresponding features significantly contribute to their interpretation (for more distinctions among the types of conditional clauses see Section 2.3). While in (1) the conjunction explicitly marks the semantic relation between the two clauses (cf. the above domain of conjunctions), the markers in [*you mow the lawn*] in examples (2) through (4) affect the status of the information, namely its reality (cf. the above domain of hypotheticality) and its presupposition. Such basic information is crucial for constructing meaning out of texts and for producing argumentative texts in the process of Critical Online Reasoning (Nagel et al., 2022; Zlatkin-Troitschanskaia et al., 2026).

Based on the findings in Mehler et al. (2026) and based on the fundamental role of the semantics of the above three grammatical domains for the understanding of texts in multiple-document environments and for producing task responses in terms of the third facet of Critical Online Reasoning (REAS: Reasoning based on Evidence, Argumentation and Synthesis; Nagel et al., 2022, Zlatkin-Troitschanskaia et al., 2026), our study is based on the following hypothesis:

Hypothesis: The scores assigned to students’ task responses correlate with certain individual grammatical features from three specific semantic domains.

Our main analysis will be qualitative, focusing on the examination of whether specific usage patterns of grammatical features are associated with high and low performance. An additional quantitative analysis compares different feature classes to assess their predictive power in distinguishing students’ performance levels. Finally, the study investigates whether a small set of semantic features is sufficient for such predictions, thereby supporting the interpretability of the resulting models. In doing so, it builds on the notion of bisimulation between the linguistic conceptualization of the educational-science rater model and its computational approximation through the prediction of corresponding rater scores, as developed by Mehler et al. (2026). This approach implements a form of computational hermeneutics in which automated predictions remain traceable to the underlying linguistic model and are therefore linguistically interpretable.

The paper is structured as follows: Section 2 is concerned with grammatical features. The first part presents a short survey of the features used in the existing approaches (cf. above) and the extent to which the semantic features in our study (modality, irrealis/mood and evidentiality, conjunctions) are already integrated. The second part highlights how the features from the three grammatical domains are related to approaches of Multiple Text Comprehension, in particular List and Alexander (2019), and their role in the context of writing skills as they manifest themselves in text production (McCarthy et al., 2022). Finally, the third part provides a detailed description of our feature model. Section 3 describes the methodology. Sections 4 and 5 present the quantitative and qualitative analyses respectively. Section 6 contains a brief conclusion and a discussion of the limitations of the study.

# 2. Linguistic features and strategies for developing cross-textual links and critically integrating information across texts

## *2.1 Grammatical features—from text comprehension to multiple text comprehension*

The crucial role played by grammatical features has already been recognized in the early work on the importance of language in cognitive processes underlying text comprehension, prominently represented by the Discourse Comprehension Model (Kintsch & van Dijk, 1978; van Dijk & Kintsch, 1983; Kintsch 1988) with its three levels of surface structure, textbase and situation model. Since the introduction of this model, important aspects of grammar and its role in text comprehension have been discussed in the literature (also cf. Section 2.2). The Discourse Comprehension Model starts from the lexical meanings of words as they are activated from semantic memory and the syntactic structures used for constructing propositional meaning. In addition to lexical meanings, this model addresses syntactic structures as they are used for expressing relations between lexical items such as hierarchical sentence structure (superordinated and subordinated clauses), passive structures, topicalization and the distribution of information according to its importance within a clause (van Dijk & Kintsch, 1983, p. 203), as well coherence in terms of temporal, causal/conditional order and situation in terms of location parameters in discourse and perspective of the different persons involved (van Dijk & Kintsch, 1983, p. 339). Zwaan and Radvansky (1998) in their survey of situation models distinguish five domains which in addition to lexical information also include grammatical markers. The features integrated into their feature model are summarized in Table 1.

- Time: Tense markers and other temporal information (e.g. adverbials)
- Space: Markers of spatial orientation and the linear order of the text
- Causation: Causal connectives/conjunctions (*because*, *therefore)*
- Intentionality: Keeping track of goals and motivations of speakers by specific goal and purposive structures, expressed by linguistic markers such as *in order to*, *for*, etc.
- Protagonists and objects: Foregrounding and backgrounding, in particular anaphoric resolution and keeping track of protagonists (referents)

Computational linguistic models link up to this research from the perspective of multiple document comprehension, using large sets of linguistic features for automated text assessment and readability. We briefly discuss two approaches. The first is Coh-Metrix (McNamara et al., 2014; McNamara et al., 2015; see Baumartz et al., 2026 for its adaptation to German and corresponding open-source reimplementation). The second is specifically concerned with the use of linguistic features in automatic readability assessments in second language learning by Weiß et al. (2021), Weiß and Meurers (2022), and Weiß (2024). Coh-Metrix comprises “hundreds of linguistic variables that are primarily related to text difficulty” (McNamara et al., 2015, p. 39). The features used in our model are mainly listed in the context of coherence as it is marked by conjunctions, among them causal (*because*, *so*), contrastive (*although*, *whereas*), additive (*moreover, and*), logical (*or*, *and*) and temporal (*first*, *until*) (McNamara et al., 2015, p. 39). In the context of vocabulary, modals are mentioned under ‘prediction modals’, which include *will*, *shall* and *wouldn’t* (McNamara et al., 2015, p. 43). In the work by Weiß and Meurers, we find the following features relevant for our study listed in the appendix to Weiß (2024, pp. 387–423): Modal verbs are mentioned in the context of syntactic complexity (percentage of modal verb clusters, percentage of half-modals, percentage of modals per verb[2] and lexical complexity (density). Mood as expressed by indicatives and subjunctives is mentioned under morphological complexity, while conjunctions/connectives are grouped under discourse complexity (additive, adversative, causal, concessive, temporal, conditional) and lexical complexity (lexical density).

Metadiscourse is concerned with the interaction between writers/speakers and readers/hearers. It focuses on the former and the way in which they engage with the latter by linguistic means for expressing their own presence with their own point of view, and for clarifying their intended meaning (Hyland, 2005a, 2005b, 2017; cf. Pearson & Abdollahzadeh, 2023 for a survey). Hyland (2005a) presents a very frequently used schema for classifying the linguistic resources used by writers/speakers for guiding their readers/hearers, distinguishing between interactive and interactional resources. Interactive resources are used by the writer to structure the text, ensuring its coherence and persuasiveness, and to enhance comprehensibility as the text is unfolding through time in relation to the reader’s increasing informedness about the topic. Interactional resources are used by writers to express their stance and to seek their readers’ engagement (Hyland 2005b). Both types of resources are divided into five categories. The categories of the interactional resources are: Transitions (*in addition*), frame markers (*to conclude*, *finally*, *first*, *in terms of*), endophoric markers (*as noted above*, *cf. Figure X*), markers of evidentiality expressing the source of information behind the statement (*according to*), and code glosses (*e.g.*, *namely*). In the case of interactive resources, the following resource categories are distinguished: hedges (*perhaps*, *possible*), boosters (*clearly*, *obviously*, *demonstrate*), attitude markers (*agree*, *prefer*, *unfortunately*, *hopefully*, *it is important*), self-mentions (pro-nominals: *I*, *my*, *you*, *your*), and engagement markers (*consider*, *note*, *you can see that*, *of course*). As the above examples show, the resources from most categories consist of lexical units comprising one or more words, but some of them also include grammatical features as they are defined in this paper and as they are expressed by individual words. The following five out of ten resource categories include grammatical features as they are discussed in this paper: transitions, framing, hedges, attitude markers, and engagement markers (for details with a few examples, cf. Table 1).

More recently, linguistic features have become prominent in education studies comparing properties of texts produced by humans (students) and by generative AI

[2] Half-modals are formed by a verb plus another verb in the infinitive as in *has to*, *seems to* and *threatens to*, covering a variety of different meanings.

models. The following three studies provide a good survey of the features studied in this context.

Herbold et al. (2023) compare human-written vs. ChatGPT-generated argumentative student essays as they were rated by a large number of teachers. The results of this large-scale study showed that ChatGPT-generated texts were rated higher. For comparing the styles of the essays, the authors selected the following six linguistic characteristics: lexical diversity, sentence complexity, use of nominalization, presence of modals, epistemic and discourse markers. The features of particular relevance from the perspective of our study are the presence of modals as expressed by modal verbs and conjunctions such as *because*, *when* (subordinating one clause under another) as well as *and, or* (coordinating two or more clauses) as instances of discourse markers.[3] (Prasad et al., 2008, p. 2962).

Clark et al. (2026) investigate whether AI models use constructions well-known for their cognitive complexity more frequently than humans do. To this end, they analyze the following constructions: Object relative clauses without *that* (as in *a first name* [*he’d never heard anyone use*]), denominal verbs (*to **calendar** it*), inanimate subjects with verbs which generally have animate subjects (***the whole conversation is eating** its own tail*), stacked nouns (***horror movie soundtrack generator***), dependency length and unattested n-grams, i.e., sequences of n words (pairs and trigrams) that were evaluated against a reference corpus. None of the constructions assessed in this study are associated with the features we focus on in our paper.

In their paper on the differences in argumentation between students and ChatGPT, Jiang and Hyland (2025) compare A-level argumentative essays written by British students with essays generated by ChatGPT. Their objective is to contribute to the identification of ChatGPT-generated texts. Methodologically, they analyze three-word bundles, i.e. sequences of three words that frequently occur in a given register (Biber et al., 1999; Biber & Barbieri, 2007), and compare their structural distribution in the two types of texts. As Jiang and Hyland (2025) demonstrate, AI-generated texts show greater lexical variation and, simultaneously, a lower frequency of three-word bundles. This suggests “that the bundles produced in ChatGPT production are more rigid and standardized” (Jiang & Hyland, 2025, p. 388). Of particular importance to our study is the fact that some three-word bundles include features of modality and clause chaining (conjunctions). The authors report sequences such as *can lead to*, *it could be*, or *would mean that* (modality) and *if there is*, *when it comes*, or *not only … **but** also* (conjunctions).

[3] Notice that Herbold et al. (2023) use the PDTB list, which treats conjunctions as discourse markers (Prasad et al., 2008, p. 2962). s

Table 1: Summary of the features relevant for this paper as addressed in this section

| **Model** | **Grammatical features discussed** |
| --- | --- |
| **Situation models** (van Dijk & Kintsch (1983); Kintsch (1983); Zwaan & Radvansky (1998) | Causation:<br>• conjunctions such as *because, therefore*<br>Intentionality:<br>• conjunctions such as *in order to*, *for* |
| **Computational linguistic models** ( | Coh-Metrix (McNamara et al., 2014; McNamara et al., 2015):<br>• Coherence: conjunctions<br>• Lexical features: prediction modals<br>Weiß et al. (2021); Weiß & Meurers (2022); Weiß (2024):<br>• Syntactic complexity: modals, half-modals<br>• Morphological complexity: mood: indicatives and subjunctives<br>• Discourse complexity: conjunctions |
| **Metadiscourse** (Hyland 2005a, 2017); Pearson & Abdollahzadeh (2023) | Interactional resources:<br>• Transitions: conjunctions such as *however*, *thus but, and, not only … but also,*<br>• Framing: conditionals (*if*)<br>Interactive resources:<br>• Hedges: modal verbs: *might*<br>• Attitude markers: some embedded by subordination (*that*) (Hyland 2005a)<br>• Engagement: modal verbs expressing necessity: *must*, *should*, *ought to* |
| **AI-generated texts vs. human-written texts** | Herbold et al. (2023):<br>• Modals: modal verbs<br>• Discourse markers: conjunctions such as *because*, *and*<br>Clark et al. (2026):<br>• None<br>Jiang & Hyland (2025):<br>• Modality : *can*, *could*, *would*<br>• Conjunctions : *if*, *when*, *not only … but also* |

While all of the above studies include a broad range of linguistic features, they do not show a particular focus on the detailed semantic analysis and the potential multifunctional use of one and the same marker depending on the context. As will be demonstrated in Section 2.3, defining the semantics of the relevant markers and assessing their concrete meaning in a given text for annotation requires careful qualitative analysis.

## *2.2 Linking grammatical features to multiple text comprehension and production*

While the pioneering studies of the Discourse Comprehension Model (Kintsch & van Dijk, 1978; van Dijk & Kintsch, 1983; Kintsch, 1988) were based on individual texts, the increasing need for more complex reasoning skills, which grew alongside the proliferation of online texts, has led to a new focus on multiple document reading (Rouet, 2006; Britt et al., 2012; Braasch & Bråten, 2017; Richter & Maier, 2017; Rouet et al., 2017; Britt et al., 2018; Goldman & Brand-Gruwel, 2018; List & Alexander, 2019; for surveys, see List & Alexander, 2017; Primor & Katzir, 2018).

A prominent model of multiple text comprehension is the Documents Model Framework (DMF; Britt et al., 1999; Perfetti et al., 1999; Britt et al., 2012). This model understands individual texts as social entities produced by specific authors and their purposes within a given context. In such a context, readers of multiple documents create and link two mental constructions: (i) the integrated mental model, which assembles the reader’s understanding of individual texts and their assessment of often divergent, and even contradictory, information across texts and (ii) the intertextual model which reflects the reader’s attention to general information, such as authorship, credentials, date of publication and publication type. A further extension of DMF is the RESOLV model (Reader’s Representation of Reading Contexts and Tasks; Rouet et al., 2017; Britt et al., 2018). It adds a context model which represents the physical and social situation context of students before and during reading and the task model which reflects their goals and plans as they affect their decisions and actions in the process of reading.

For the purpose of situating the relevance of grammatical features within multiple text comprehension, we focus on the Integrated Framework of Learning from Multiple Texts (IF-MT; List & Alexander, 2019). This model distinguishes three strategic levels of preparation, execution and production. With its focus on the core behaviors and strategies of learners’ interactions with multiple texts, we consider the second stage of execution to be an ideal context for demonstrating how grammatical features with their meanings can be linked to a model of multiple-document comprehension and students’ performance in critical online information acquisition. Of particular importance at this stage are cognitive strategies as they interact with metacognitive strategies and behavioral skills. Cognitive strategies hone in directly on intra-textual strategies of individual text comprehension and inter-textual strategies reflecting learners’ efforts to synthesize or reconcile information from multiple texts. Linguistic features can immediately be related to strategies of text structure analysis at the intra-textual level at which learners have to decompose texts into basic structural elements such as cause/effect and compare/contrast (List & Alexander, 2019, p. 29). In this context, conjunctions as markers of semantic relations between clauses (e.g. *because* for cause, *if* for condition, *in order to* for purpose and *whereas* for contrast) explicitly establish relations between propositions. Moreover, these markers minimize inferencing by guiding students explicitly in creating a coherent mental model of the information provided in the text. Developing such a model additionally implies clarification of the probability, credibility, necessity or the source of information behind a statement as it is expressed by markers of modality, irrealis/mood and evidentiality (cf. Section 2.3 for details). Similarly, conjunctions play a crucial role when students engage in the comparison of various texts at the inter-textual level. This time, however, conjunctions are used not only to express semantic relations between clauses but also to critically evaluate statements and ideas expressed in different texts by different authors with potentially different theoretical backgrounds and objectives. In such contexts which require weighing different arguments, the semantics of contrastive conjunctions such as *whereas* and bidirectional conjunctions (see Section 2.3) such as *not only ... but also*, *the more ... the more* and *either ... or* take on special significance. Simultaneously, features of modality, irrealis/mood and evidentiality can be used to evaluate the likelihood, necessity, hypotheticality and the source of the information provided.

Although the relevance of grammatical features for multiple text use manifests itself most clearly in the intra-textual and inter-textual cognitive strategies, they may also show effects in behavioral strategies such as search/selection, and intra-textual and inter-textual navigation. In addition to these strategies of execution, features may already be incorporated into the preparation stage, where students are required to conceptualize a multiple text task by critically evaluating their personal motivations and the requirements of the expected cognitive products, as well as by using their skills in evaluating sources and the pros and cons for selecting them.

The space dedicated to the third strategic level of production in the Integrated Framework of Learning from Multiple Texts is much shorter (List & Alexander, 2019, pp. 33–34). It focuses mainly on written products such as research reports, persuasive or argumentative essays, and descriptions of experiences or opinions.[4] All of these products are seen as indicators of how successful students were at integrating, processing and comprehending documents. Although the two authors state that it can be expected that the products generated by students “will be an incomplete, and perhaps even inconsistent, rendering of what they know, believe, or feel about a topic” (List & Alexander, 2019, p. 33), what they do not address is the question of the extent to which these deficiencies could be directly related to differences in the students’ writing skills.

As was pointed out more recently by McCarthy et al. (2022), studies on the relation between (multiple) text comprehension as discussed so far and its relation to writing skills at the production level are comparatively rare (but see Allen et al., 2014; McNamara & Allen, 2017). Although there is agreement among these studies that the two perspectives of comprehension and production overlap, McCarthy et al (2022, p. 12) point out that the translation of a mental model of document content into a written text is understudied. The findings from their study even indicate “that students’ general writing ability strongly impacts the quality of a multiple-document source-based integrated essay above and beyond the contributions of strategies and skills related to reading comprehension” (McCarthy et al., 2022, p. 9). From the perspective of linguistic features, the highest score for the assessment of students’ independent writing tasks was defined as follows under “language sophistication”[5] (McCarthy et al., 2022, p. 14):

- Demonstrates lexical and syntactic sophistication and variety in word choice and syntax;
- Uses consistently appropriate word choices;
- Demonstrates a command of English spelling, grammar, and mechanics, containing few to no errors.

[4] A short passage also mentions behavioral products such as “the decisions that students make, the actions they take, or the products they purchase” (List & Alexander (219: 34).

While these criteria are certainly relevant for text production, they are unspecific in terms of the detailed semantics and pragmatics of grammatical markers used for creating a coherent argumentative text which clearly defines the overall epistemic status of individual units of information and how they relate to each other. Thus, syntax, vocabulary choice and general aspects of command of language clearly matter, but what if the concrete semantic and pragmatic grammatical means are used in an incoherent way? Since this is important both at the level of comprehension as well as at the level of production, the features discussed in this paper may be used for bridging both perspectives even though our study is ultimately limited to the analysis of written responses by students to specific tasks.

### *2.3 The linguistic features and the annotation system based on them*

The features discussed in this paper are concerned with grammatical domains and categories. Features have been discussed across a large number of linguistic approaches. While some approaches include social and ecological perspectives (Systemic Functional Grammar, Halliday & Matthiessen, 2014) or discourse analysis and social semiotics (Lemke, 1989, 1995), our approach (Mehler et al., 2026) is anchored in linguistic typology, with its focus on patterns of cross-linguistic variation worldwide (Song, 2011) and its modeling in theories of grammar such as Functional Discourse Grammar (Hengeveld & Mackenzie, 2008), the specific model underlying our analysis. From such a perspective, features are not assigned a priori to socially and culturally grounded functional domains as in Halliday and Matthiessen (2014) and Lemke (1989, 1995). They rather constitute a system of its own right, whose validity is confirmed through systematic analysis a large body of the world’s languages. Against this background, they form an inventory that can not only be used for comparing linguistic systems but also for comparing texts such as the students’ responses in our CORE dataset.

[5] The other scoring criteria were: argumentation, source use and inferencing, and organization (McCarthy et al., 2022, pp. 13–14).

The remainder of this section presents the individual features, as annotated for this study, in the three semantic domains of (i) modality, (ii) irrealis/mood and (iii) semantic linkers between clauses (conjunctions).

## I. Modality features

In German, similarly to English, modality is mostly expressed through modal verbs such as *können* ‘can’, *sollen* ‘shall’, and *müssen* ‘must’. As in English, there are also more complex constructions such as *wir haben zu arbeiten* ‘we have to work’ (‘have’ plus the lexical verb in the infinitive). For the semantics of modality, we largely adopt the approach of Van der Auwera and Plungian (1998), which is considered standard in linguistic typology. The reason for this is that the classical distinction (see Lyons, 1977, pp. 787–783 on its foundations in logic) between epistemic modality (truth status of a statement/proposition in terms of its certainty or probability) on the one hand and deontic modality (degree of necessity or obligation behind a statement/proposition) in the other is not sufficient for describing the functions of modality as they are typically expressed by the relevant linguistic markers, among them modal verbs in both German and English.

Van der Auwera and Plungian’s (1998) model combines the factors of semantic scope and the question of whether the marker has scope over the entire statement/proposition or whether only aspects internal to the statement/proposition are affected. If the former applies, we are in the domain of epistemic modality (MOD.EPIST in our annotation framework), where no enabling or compelling factors (circumstances or persons) are involved. In a statement like (5), the whole proposition of John’s arrival is presented as uncertain (Van der Auwera and Plungian, 1998, p. 81).

(5) *John **may** have arrived*.

The term “participant” refers to nominal expressions denoting enabling/compelling factors, which are either semantically included in the event described by the statement/proposition (participant-internal) or external to it (participant-external). More precisely, participants correspond to nouns in the function of first arguments within a proposition. The prototypical case of deontic modality (MOD.DEONT) is participant-external, i.e., the first argument (normally the subject of the clause) does not enable or compel the remaining part of the proposition. In examples (6) and (7)[6], the subject (*Hans*) is not involved in enabling or compelling the proposition as a whole. There is an external force or norm which either enables it in terms of a permission as in (6) or forces it to happen in the sense of an obligation as in (7):

(6) *Hans **kann** jetzt gehen.* ‘John may leave now.’ [Permission]

[6] Examples (6) and (7) are translated into German from the English examples in Van der Auwera and Plungian (1998, p. 81).

(7) *Hans **muss** jetzt gehen*. ‘John must leave now.’ [Obligation]

A third type of modality, sometimes called ‘dynamic modality’ (Palmer, 1979, 2001)[7], is non-deontic and simply expresses possibility or necessity without the deontic component of permission and obligation in terms of personal and societal norms. This type comprises two subtypes in terms of Van der Auwera and Plungian (1998). We subsume both of them under the label MOD.OTHER. The first case concerns participant-internal modality, which indicates either possibility or necessity in the sense that the remaining proposition relates to the ability or capacity of the first argument, Hans (8) or to its needs (9).[8]

(8) *Hans **kann** mit fünf Stunden Schlaf auskommen.*
‘John can get by on five hours of sleep.’ [Ability/capacity]

(9) *Hans **muss** jede Nacht zehn Stunden schlafen.*
‘John needs to sleep ten hours every night.’ [Necessity]

The second case of dynamic modality belongs to participant-external modality. This is illustrated in (10a)[9], where the modal verb expresses the possibility of the proposition [you take bus no. 66 to get to the train station]. There are several bus lines going to the station and it is possible for the hearer (subject) to take bus line 66. In contrast, example (10b) could be uttered in a situation where there is only one bus line going to the station. Thus, there is an external necessity to take bus no. 66, which corresponds to the prototypical case of deontic modality in terms of obligation and requires the form *müssen Sie* ‘you must’ as in (10b).

(10a) *Zum Bahnhof **können** Sie Bus-Linie 66 nehmen.*
‘You can take bus no. 66 to the train station.’

(10b) *Zum Bahnhof **müssen** Sie Bus-Linie 66 nehmen.*
‘You must take bus no. 66 in order to get to the train station.’

Finally, grammatical markers can not only express more than one modal function as one can see from the occurrence of the same modal verbs in various types of modality from (5) through (10). Their function can also overlap with other domains, particularly with indirect evidentiality, in which the source of information is explicitly declared as not based on first-hand evidence. Depending on the prototypical meaning of the marker, we annotate them as MOD.EPIST/OTHER or MOD.DEONT/OTHER.

[7] There are different definitions, depending on individual approaches; see Nuyts (2016) for a survey.

[8] Examples (8) and (9) are adaptations of the English examples in Van der Auwera and Plungian (1998, p. 80).

[9] Both examples in (6) are again slightly adapted German versions from Van der Auwera and Plungian (1998: 80).

The five annotations in detail with an example from the students’ responses[10] are:

### 1. MOD.EPIST: Epistemic modality

In the following example, *könnte* ‘could’ (the subjunctive of *kann* ‘can’) is only concerned with the probability/uncertainty of the whole proposition.

(11) *Ein Standort mit stabilen und kostengünstigen Energiequellen* ***könnte***{MOD.EPIST} *langfristig wettbewerbsfähiger sein.*
‘A location with steady and inexpensive energy sources could be more competitive in the long term.’

### 2. MOD.DEONT: Deontic modality

In the following example, there is a participant-external factor introduced by previously mentioned reasons which enables the addressee of the message to action the content expressed by *gewählt* ‘selected’ in the sense of a permission or weak obligation. This use of *sollte* ‘should’ occurs frequently in the texts because the task involved writing a recommendation to a superior.

(12) *Aus diesen Gründen* ***sollte***{MOD.DEONT}{IRR} *der Standort so gewählt werden,* [*dass das Unternehmen niedrige Stromkosten zu zahlen hat.*]
‘For these reasons, the location should be selected so that the company incurs low electricity costs.’

### 3. MOD.OTHER: Non-deontic participant-internal or participant-external modality

In (13), the modal form *kann* ‘can’ is used in a participant-external context but its meaning is non-deontic. What is pointed out is that the external factors of ‘insulation and energy recovery’ create a possibility for ‘saving energy costs’.

(13) *Denn durch Dämmung und Energiezurückgewinnung* ***kann***{MOD.OTHER} *man viel Energiekosten sparen.*
‘With insulation and energy recovery one can greatly save energy costs.’

### 4. MOD.EPIST/OTHER: Ambiguous modality, epistemic/other

This feature is concerned with ambiguity between epistemic and participant-internal/external non-deontic modality or with deontic modality. In (14), the statement in the *but*-clause could be interpreted either in the sense that the whole proposition is epistemically possible or in terms of participant-internal modality with [the shortage of skilled workers in specialized areas] as the factor on which the possibility depends.

[10] For the excerpts from students’ task responses cited in this section we have corrected obvious grammatical and typological errors in order to make the presentation of the relevant grammatical properties clearer.

(14) *Der Arbeitsmarkt zeigt eine gewisse Stabilität, jedoch* ***kann***{MOD.EPIST/OTHER} *der Fachkräftemangel in spezialisierten Bereichen zu einem Anstieg der Personalkosten führen.*
‘The job market shows some stability, but the shortage of skilled workers in specialized areas can lead to an increase in labor costs.’

In (15), *kann* ‘can’ may refer either to the uncertainty of the statement in the *da*-clause, reinforced by the use of the adverbial *eventuell* ‘possibly’ (which would make it an example of epistemic modality), or it may express that the subject expressed by the impersonal pronoun *man* ‘one’ is allowed to expect subsidies (i.e., deontic modality).

(15) *Diese Quelle unterstützt bereits den politischen Faktor, da man in bestimmten Gebieten eventuell mit Förderungsmitteln, oder vergünstigten Gewerbesteuern rechnen kann*{MOD.EPIST/DEONT}.
‘This source already corroborates the political factor because one can possibly expect subsidies or reduced trade taxes.’

### 5. MOD.DEONT/OTHER: Ambiguous modality: deontic/other

The following example is written in a context in which the special transport conditions are known from hearsay. For this reason, *müssen* ‘must’ is ambiguous—it may be interpreted as deontic in terms of obligation or in terms of indirect evidentiality.

(16) *Zudem sollte er gut angeschlossen sein an die Infrastruktur,* [*da die Sondermaschinen unter besonderen Bedingungen transportiert werden* ***müssen*** {MOD.DEONT/OTHER}].
‘Moreover, it [the location] should have good connections to the infrastructure because the special machines have to be transported under specific conditions.’

## Irrealis/mood and evidentiality

Irrealis (cf. also mood) is associated with different verb forms as in subjunctive I and II in German, and similar forms in other languages (e.g. Spanish). They typically express the hypothetical status of a proposition or evidentiality (Aikhenvald, 2004).

Hypotheticals assess the extent to which a given proposition is true in the context of hypotheticality. They are of particular relevance in conditional clauses (see examples (2) and (3) in Section 1). We distinguish between realis forms typically expressed in German by the indicative forms of verbs (present, future, past, perfect, etc.) and the irrealis forms or subjunctives. In conditional clauses, both forms are hypothetical, with the difference that the indicative form marks that the propositional content of the clause is interpreted as real (*realis*) within the hypothetical world, while it is characterized as unreal (*irrealis*) with the subjunctive II form.

Evidentiality refers to the grammatical expression of the source of information on which the content of the utterance is based, e.g., whether the information is based on the direct/experienced evidence of the speaker or indirect evidence (e.g. hearsay, inference from context; see Willett 1988, Aikhenvald 2004). In German, evidentiality manifests itself in the verb *sollen* ‘shall’ in specific contexts[11] and in the opposition between the indicative vs. subjunctive I forms of the verb (*ist* vs. *sei* in the case of the copula ‘to be’). By choosing *ist,* the speaker indicates that the information provided stems from direct evidence, while the subjunctive I *sei* implies that the information provided stems from indirect evidence, typically reported speech or hearsay.

### 6. HYP.RLS: realis

In German sentences, the indicative form of the verb expresses realis meaning. Because this is the unmarked and most frequent sentence type, we exclusively annotate for this category in conditional sentences where it gets a hypothetical interpretation as real under a given condition (see COND, BICOND, etc.).

(17) *Das ist nur möglich,* [*wenn*{COND.COND} *der neue Standort ein gutes Verkehrsnetz* ***hat***{HYP.RLS}].
‘This is only possible if the new location has a good traffic system.’

### 7. IRR: Irrealis and \IRR:

The form *wäre* ‘would be’ describes the proposition as not real, possibly with the additional implication that it is desirable.

(18) *Ein städtisches oder gar industrielles Umfeld* ***wären***{IRR} *daher ideal.*
‘An urban or even industrial environment would therefore be ideal.’

### 8. IRR.COUNTERF: Counterfactual

We have not found any attestations in our current text corpus. We keep this feature for future research.

### 9. EVID.INDIR: Indirect evidentiality

In the following example, the subjunctive I form *solle* indicates indirect evidentiality.

(19) *So* ***solle***{EVID.INDIR} *der Strompreis in Euro/MWh im Laufe des Jahres 2024 von 128,1 auf 139,9 Euro steigen.*
‘The price of electricity is said to have increased from €128.1 to €139.9 per MWh over the course of 2024.’

[11] An example would be *Das soll ein guter Film sein* in the interpretation ‘This is [said to be] a good film.’

## III. Semantic linkers at the clause level

There are various ways to classify adverbial clauses. We follow Hengeveld (1998) and general insights from Functional Discourse Grammar (FDG; Hengeveld & Mackenzie, 2008). Given our specific focus on the contribution of linguistic features to Critical Online Reasoning, our paper focuses on the semantics of the forms. For this reason, differences in the morphological structure of the markers and different word order syntax within the clause are of secondary importance. Consequently, no distinction is made between conjunctions such as *weil* ‘because’, conjunctional adverbs such as *deshalb* ‘therefore’ and *weshalb* ‘for which reason’. Although we make this distinction in the labeling of our annotation system (CONJ.CAUSE for causal conjunctions, CONJ.ADV.CAUSE for conjunctional adverbs and CONJ.WH.CAUSE for linkers formed by a *wh*-element), the three types will be summarized under the same semantic heading, i.e. CAUSE in the examples discussed here. The same applies to the relations of means or manner (feature 12), and temporal (feature 13), adversative (feature 14), and concessive relations (feature 22).

An important aspect that is rarely discussed is the level at which clausal linkers operate. This aspect is addressed systematically in typologically oriented theoretical approaches, namely Functional Discourse Grammar (Hengeveld, 1998: Hengeveld & Mackenzie, 2008) and in Role and Reference Grammar (Van Valin, 2005). We adopt the approach of Functional Discourse Grammar for our analysis because it also integrates the dimension of interaction at the discourse level. Starting from propositional content and lexical meaning, it adds layers of increasing scope for cues supporting critical information assessment. In this paper, we focus on two levels: the Representational Level, concerning linguistic semantics, and the Interpersonal Level, concerning interaction between the speaker and the hearer (Hengeveld & Mackenzie, 2008; Keizer, 2019; Hengeveld, 2023). These two levels are of particular importance for distinguishing between cause, reason and explanation clauses (features 15–17), for conditionals (features 18–21) and for concessives (feature 22).

Linkers denoting cause and reason both belong to the Representational Level. However, clauses denoting cause (feature 15) are concerned with the reality of the proposition, while reason clauses (feature 16) are concerned with truth status and their evaluation through propositional attitudes. In (20a), the subordinated clause simply describes the event that causes the event in the main clause, while in (20b) the adverbial clause expressing reason has a more indirect causal effect on the event in the main clause, providing the considerations/reasons that led a participant in the main clause (*Jenny*) to enact it (*went home*). In contrast to cause clauses, reason clauses (20b) allow for expressing propositional attitudes. This can be seen from the fact that reason clauses can take various additional expressions which assess their reality from the perspective of a participant in the main clause as in (20c).

(20a) Cause (Hengeveld, 1998, p. 346):<br>
*The fuse blew **because** of our overloading the circuit.*<br>
*Die Sicherung ist durchgebrannt, **weil** wir den Stromkreis überlastet haben.*

(20b) Reason (Hengeveld, 1998, p. 346):
*Jenny went home **because** her sister visited her.*
*Jenny ging nach Hause, **weil** ihre Schwester sie besuchte.*

(20c) Reason (adapted from Hengeveld, 1998):
*Jenny went home **because** her sister <u>possibly</u> visited her.*
*Jenny ging nach Hause, **weil** <u>möglicherweise</u> ihre Schwester sie besuchen <u>könnte</u>.*

Explanation clauses as in (21a) differ from reason clauses in that they operate at the Interpersonal Level, taking the perspective of the speaker. They explain the speaker’s considerations that led to the event described in the main clause. For this reason, they are compatible both with information that expresses the speaker’s assessment of the event in terms of modality (*nicht kann* ‘cannot’) and, crucially, also with speech act adverbials referring to the speaker’s stance (*ehrlich gesagt* ‘honestly’) as in (21b).

(21) a. *Jenny isn’t here, **for** I don’t see her.* (Hengeveld, 1998, pp. 346–347)
*Jenny ist nicht hier, **da** ich sie nicht sehe.*
b. *Jenny isn’t here, **for** I <u>cannot</u> see her. / Jenny isn’t here, **for**, <u>honestly</u>, I <u>cannot</u> see her.*
*Jenny ist nicht hier, **da** ich sie nicht sehen <u>kann</u> / **da** ich sie <u>ehrlich gesagt nicht</u> sehen <u>kann</u>.*

Conditionals have partly been introduced in Section 1. The constructions discussed there are related to the Representational Level. The realis conditional in (2), the irrealis conditional in (3) and the counterfactual conditional in (4) are all concerned with the reality or unreality of the situation denoted by the *if*-clause and are annotated by COND or COND.INV under feature 18. Another type of conditional operating at the Relational Level are biconditionals (COND.BICOND), which are of particular interest in scientific texts because they are more explicit than conditionals such as (2), repeated here (22):

(22) *If you mow the lawn, I give you $10.*

In this example, it is not clearly stated what happens in the case the content of the *if*-clause does not materialize. This uncertainty is avoided by the use of biconditional forms. Logically, they are defined as compound statements consisting of two propositions *p* and *q* which are true only if both components share the same truth value (cf. Liu, 2019, pp. 3–4 for a short survey). They are expressed by conjunctions such as *nur wenn* ‘only if’ or *genau dann wenn* ‘if and only if, iff’.

(23) *If and only if you mow the lawn, I give you $10.*

Conditional conjunctions (or more complex expressions with conditional function) are also used at the Interpersonal Level to express meanings which are not strictly conditional. The details of their categorization are still open to discussion, depending on different theoretical approaches. All cases are dialogic in the sense that their interpretation includes the perspective of the speech-act participants (the speaker and the hearer). A famous case in point since Austin (1956) are so-called “biscuit”-conditionals, in which the content of the *if*-clause makes the information of the main clause relevant to the hearer. The name of this construction comes from the following example.

(24) *There are biscuits on the sideboard **if** you want them.*

Hengeveld & Mackenzie (2008, pp. 275–276) describe similar examples as instances of “reflexive language”. In a second type, called “premise conditionals” by Haegeman (2003), the clause marked by a conditional describes the “privileged context” for interpreting the clause associated with it. Thus, (25) “expresses the premise leading to the question raised in the matrix clause” (Haegeman, 2003, p. 318):

(25) *If, **as you say**, it is going to rain this afternoon, why don’t we just stay at home and watch a video?* (Haegeman, 2003, p. 317).

Cases such as (24) and (25) are annotated as COND.BISCUIT or, if conditionality is expressed by inverted order of the subject and the verb, COND.INV.BISCUIT (feature 20).

Finally, German belongs to the vast number of languages where markers such as *wenn* ‘if, when’ can express temporality as well as conditionality (Thompson et al., 2007; Olguín Martínez, 2023). The cases ambiguous between these two meanings are annotated as COND/TEMP (feature 21).

Concessives are partially related to conditionals. They are based on two events A and B and the expectation that if event A is true, B is not true. The function of the concessive in such a situation is to express that B is true as well, against expectation (Hengeveld, 1998, p. 354). Such a correlation between two clauses can operate either at the Representational Level or at the Interpersonal Level (Hengeveld & Mackenzie, 2008, pp. 54–55). Since the concessive relation in (26) between the propositions [the work took longer than expected] and [it was easy] is incompatible with an expression of a speaker’s attitude as indicated by the asterisk symbol [*], it belongs to the Representational Level. In contrast, speaker’s attitude can be expressed in a sentence as in (27), which belongs to the Interpersonal Level (both examples from Hengeveld & Mackenzie, 2008, pp. 54–55).

(26) *Although* [**I concede that*] *the work took longer than expected it was easy.*

(27) *The work was fairly easy, although, (**I concede that**) it took me longer than expected.*

Below we illustrate the use of each of the features described above with an example from the students’ responses.

### 10. Purposive conjunctions: CONJ.PURP1

Purpose clauses express an explicit goal that is to be deliberately pursued in order to bring about the state of affairs described in the subordinate clause. In the following example, the goal is successful relocation. The intentional relation between the main clause and the purpose clause is further enhanced by the deontic use of *müssen* ‘must’ in the main clause.

(28) *Soziale, infrastrukturelle und ökonomische Faktoren müssen in einem ausgewogenen Verhältnis stehen,* [***um***{CONJ.PURP1} *einen erfolgreichen Standortwechsel zu gewährleisten*.]
‘Social, infrastructural, and economic factors must be balanced in order to ensure a successful relocation.’

### 11. Consecutive conjunctions: CONJ.PURP2

In contrast to purpose clauses, consecutive clauses express a result or a consequence rather than a goal. In addition, consecutive clauses do not necessarily require an intentional relation between the subordinate and the main clause. In the following example, the deontic use of *sollte nicht* ‘should not’ in the main clause does not imply necessity as it would be the case with *darf nicht* ‘must not’.

(29) *Der Immobilienmarkt sollte beim Standort auch nicht überlastet sein,* [***sodass***{CONJ.PURP2} *die Mitarbeiter in der entsprechenden Zeit ohne Probleme eine Immobile finden.*]
‘The housing market at the location should not be overheated [so that employees have no trouble finding accommodation in due time].’

### 12. Marking of means and manner relations: CONJ.MEANS, CONJ.ADV.MEANS, CONJ.WH.MEANS

This group of markers denotes an instrumental relation between the two clauses involved. One clause expresses the means or manner by which the other clause is realized. In the following example, the clause introduced by the conjunction *indem* ‘by …ing’ denotes the means by which the content of the main clause can be achieved.

(30) *Am leichtesten lassen sich die Energiekosten reduzieren,* [***indem***{CONJ.MEANS} *die Bundesländer mit den billigsten Strompreisen in Betracht gezogen werden.*]
‘The easiest way to reduce energy costs is by considering the federal states with the lowest energy prices.’

## 13. Marking of temporal relations: CONJ.TEMP, CONJ.ADV.TEMP, CONJ.WH.TEMP,

The basic temporal relations expressed by clausal linkers correspond to the three basic distinctions that characterize tense systems in general (Comrie, 1985), i.e. anteriority (*nachdem* ‘after’), posteriority (*bevor* ‘before’) or simultaneity (temporal overlapping; *als* ‘when’, *während* ‘while, whereas’). The following example illustrates the temporal relation of simultaneity between the events or states of affairs described in the subordinate and the main clause.

(31) *Eine effiziente Mobilität ist für den reibungslosen Geschäftsbetrieb entscheidend,* [***während***{CONJ.TEMP.SIM} *eine gute Gesundheitsversorgung das Wohlbefinden der Belegschaft gewährleistet*.]
‘Efficient mobility is crucial for smooth business operations while [at the same time/simultaneously] good healthcare ensures the well-being of employees.’

## 14. Marking of adversative relations: CONJ.ADVRS, CONJ.ADV.ADVRS, CONJ.WH.ADVRS

Adversative relations establish relations of contrast or opposition between the propositions in the two clauses. They are expressed by coordinative conjunctions such as *aber* ‘but, however’, *sondern* ‘but’, *doch* ‘but, however’, subordinating conjunctions such as *während* ‘while, whereas’, *wohingegen* ‘whereas, in contrast’, and conjunctive adverbs such as *jedoch* ‘but, however’, *dagegen* ‘on the other hand, in contrast’. The following example illustrates the use of *jedoch* ‘but, however’.

(32) *Derzeit sind die Energiepreise stabil,* ***jedoch***{CONJ.ADV.ADVRS} *können kurzfristige Schwankungen auftreten, insbesondere aufgrund geopolitischer Ereignisse.*
‘Currently, energy prices are stable, but short-term fluctuations can occur, especially as a result of geopolitical events.’

Of particular interest is the marker *während* ‘while’ whose semantics of simultaneity (cf. (31)) can also extend into the adversative function for contrasting two propositions about temporally simultaneous events (or states of affairs as in (33)).

(33) *Dabei sind harte Standortfaktoren solche, die für ein Unternehmen leicht messbar und kostenmäßig berechenbar sind,* [***während***{CONJ.ADVRS/TEMP} *weiche Standortfaktoren durch subjektive Einschätzungen geprägt sind*] ...
‘Hard location factors are those that are easily measurable and can be calculated in terms of cost for a company, whereas soft location factors are characterized by subjective assessments …’

## 15. Marking of causal relations: CONJ.CAUSE, CONJ.ADV.CAUSE, CONJ.WH.CAUSE

In the following example the proposition in the *da*-clause is marked as real as further indicated by the future tense indicative verb form *wird* ‘will’ in the main clause and therefore constitutes a direct cause for the event in the main clause.

(34) *Dieser Trend wird auch für 2025 so fortgesetzt,* [***da***{CONJ.CAUSE} *am 01.01.2025 der Mindestlohn auf 12,82€ steigt.*]
‘This trend will continue in 2025 because the minimum wage will rise to €12.82 on 01/01/2025.’

## 16. Marking of reason relations: CONJ.REASON, CONJ.ADV.REASON, CONJ.WH.REASON

In the following example the proposition in the *da*-clause is concerned with its truth status, which is evaluated as uncertain by the writer. The content expressed by this clause [meeting the needs of the employees] serves as the reason for considering that the first argument (the employees) may or may not enact the action described by the main clause (move away).

(35) *[Dies sorgt dafür, dass die Angestellten ein Teil der Firma bleiben und nicht nach kürzester Zeit wieder wegziehen,* [***da***{CONJ.REASON} *ihnen elementare Bedürfnisse, sowohl im ökonomischen Bereich, als auch im sozialen Bereich, nicht erfüllt werden können.*]
‘This ensures that the employees stay on with the company and do not move away again shortly after because their elementary economic as well as social needs cannot be met.’

## 17. Marking of explanation relations: CONJ.EXPL, CONJ.ADV.EXPL, CONJ.WH.EXPL

Explanation function belongs to the Interpersonal Level and includes the speaker’s perspective. In the following example the author’s stance is made explicit by the use of the adverbial *glücklicherweise* ‘luckily’.

(36) [***Da***{CONJ.EXPL} *man glücklicherweise nicht auf Laufkundschaft angewiesen ist,*] *spielt es auch keine Rolle, dass diese Bundesländer keine hohe Bevölkerungsrate vorzuweisen haben.*
‘Since one is fortunately not dependent on walk-in customers, it also does not matter that these federal states do not have large populations.’

## 18. Conditional relation: COND; inverted conditionals: COND.INV

Given that we have already exemplified this in (2) to (4) in Section 1, only one example will be given here. The example below is an instance of a realis conditional. The content of the *if*-clause is presented under the condition that it is real [‘they take their families with them’], which paves the way for using an irrealis form (*würden* ‘would’) in the main clause in case the assumed reality of the *if*-clause is not confirmed.

(37) *Es ist auszuschließen, dass Mitarbeiter den Schritt nach Bremen mittragen würden*{IRR}, [***wenn***{COND} *sie ihre Familien nicht mitnehmen können*{HYP.RLS}.]
‘It can be ruled out that employees would go along with the relocation to Bremen if they cannot take their families with them.’

## 19. Biconditionals: COND.BICOND

The conjunction *nur wenn* ‘only if’ expresses biconditionality.

(38) [***Nur wenn***{COND.BICOND} *der Standort für die Mitarbeitenden attraktiv ist*{HYP.RLS}]*, kann das Unternehmen erfolgreich umziehen und produktiv weiterarbeiten.*
‘Only if the location is attractive to employees the company can successfully relocate and continue to work productively.’

## 20. Biscuit conditionals: COND.BISCUIT; inverted biscuit conditional: COND.INV.BISCUIT

The conditional clause, in this example expressed by inverting the normal (unmarked) ordering of the subject and the verb, expresses the perspective of a potential speaker, marked here by an impersonal pronoun *man* ‘one’. Thus, the writer does not explicitly refer to themselves but clearly points to an external perspective from which this proposition is viewed.

(39) [***Schaut***{COND.INV.BISCUIT}{HYP.RLS} *man sich die Effizienz der Personalkosten an*]*, sind diese relativ Standortunabhängig reduzierbar.*
‘If one looks at the efficiency of labor costs, they can be reduced relatively independently from the location.’

## 21. Conditional/temporal ambiguity: COND/TEMP

As is often the case in German as well as in other languages, the conjunction *wenn* ‘if, when’ in the following example is ambiguous and can be interpreted as either conditional or temporal.

(40) *So ist häufig das zukünftige Wachstum höher,* [***wenn***{COND/TEMP} *das aktuelle Wachstum auch schon hoch ist*.]
‘Future growth is often higher **if** the current growth is already high, too.’
‘Future growth is often higher **when** the current growth is already high, too.’

## 22. Marking of concessive relations: CONJ.CONCESS, CONJ.ADV.CONCESS, CONJ.WH.CONCESS

In the context of two events A and B, concessives express that B is true against expectation (Hengeveld, 1998, p. 354). In the following example, the expectation is that if the number of organ transplants increases there will be no further challenges. The concessive form indicates that this expectation is not borne out.

(41) *Die Zahl der weltweiten Organtransplantationen steigt.* ***Dennoch***{CONJ.ADV.CONCESS} *gibt es drei Herausforderungen, die angegangen werden müssen.*
‘The number of organ transplants worldwide is rising. Nevertheless, there are three challenges that must be tackled.’

Similarly, in the following example the process mentioned in the main clause is presupposed to develop quickly under the condition presented in the concessive clause, but this does not apply.

(42) [***Auch wenn***{CONJ.CONCESS} *sich die Löhne weiter angleichen,*] *geht dies doch sehr langsam vonstatten* […].
‘Even though the wages continue to equalize this proceeds in a very slow manner.

## 23. Concessive conditionals: CONDCONCESS

Concessive conditionals are semantically conditionals, but they are characterized by a set of propositions [$p_1$, $p_2$, $p_3$, …] in the *if*-clause and a single consequence *q* in the main clause (in contrast to [if *p*, then *q*] for conditional clauses; Haspelmath & König, 1998; for a good survey see Bossuyt & Daveloose, 2026). There are different types of concessive conditionals. Most commonly, they are discussed in the context of Scalar Concessive Conditionals, where the conditions are ranked along a contextually defined order and the one taking the highest value on the scale is selected as the relevant condition. The most common conjunctions used in this function are *even if* in English and *selbst wenn* in German.

(43) Haspelmath & König (1998, p. 563):
***Even if*** *we do not get any financial support, we will go ahead with our project.*

As Haspelmath & König (1998) pointed out, the propositions $p_1$, $p_2$, $p_3$, ... in the conditional clause can also occur in other semantic relations. In Alternative Concessive Conditionals, there are two propositions p in an alternative relation as in (44a), while all possible options of *p* are included in Universal Concessive Conditionals (44b). The following two examples are again from Haspelmath & König (1998, p. 563).

(44a) *Whether we get any financial support or not, we will go ahead with our project.*

(44b) *No matter how much (/However much) financial support we get, we will go ahead with our project.*

Example (45) is an instance of a Universal Concessive Conditional. The condition includes all shifts and locations that could be relevant for the situation at hand.

(45) *Es ist nachhaltig für das Unternehmen, wenn ihre Mitarbeiter, **egal** zu welcher Schicht und wo*{CONDCONCESS}*, es immer zur Arbeit schaffen.*
‘It is sustainable for the company if the employees always make it to work, no matter which shift they are on or where they are.’

### 24. Bipartite conjunctions: CONJ.BIPART

In bipartite constructions or correlative constructions, both clauses are marked by a conjunction. They express various semantic relations, among them additive (*nicht nur ... sondern auch* ‘not only … but also’), disjunctive coordination (*entweder ... oder* ‘either … or’) and comparative, as in the following example.

(46) [***Je** niedriger der Hebesatz ist*]*,* [***umso***{CONJ.BIPART} *weniger Gewerbesteuern sind abzuführen*].
‘The lower the tax factor, the less trade tax is due.’

## 3. Methodology

### *3.1 Data sources*

The data comes from the CORE project (Zlatkin-Troitschanskaia et al. 2023) which investigates Critical Online Reasoning defined as a set of self-regulated skills for searching, evaluating, selecting, processing, and using online information to solve problems (Molerov et al. 2020). To measure these skills the project developed real-life scenario-based performance tasks, both general and domain-specific, which undergraduate students were asked to solve based on unrestricted internet search. The specific domains the project focused on are economics and medicine. Participants were tasked with writing responses of about 200 words.

Each individual task is further divided into three task types designed to additionally measure changes in the students’ competence development through time based on the Model of Domain Learning (MDL; Alexander, 2004) with its three levels of development, namely acclimation, competence, and proficiency/expertise (Zlatkin-Troitschanskaia et al. 2023). The “fundamental” tasks target fundamental reasoning aimed at clarifying concepts (the level of acclamation); The “practical” tasks involve decision-making based on practical reasoning where participants were tasked with providing practical argument-based advice (the level of competence); The “trans-disciplinary” tasks require transdisciplinary reasoning to address multi-perspective problems (the level of proficiency). Each participant was asked to complete two out of three types of the same task.

Our analysis focuses on 100 texts from the domain-specific task in economics titled “Start-up” in which participants were asked to assess the relevant economic criteria based on online sources and formulate advice regarding relocating a start-up company to a different federal state, and present the results, with argumentation, to the company director. Our sample of 100 texts was selected out of the total of 205 for this specific task in the first measurement phase (t0) involving first year undergraduate (B.A.) students, evenly split between different task types (fundamental, practical, and transdisciplinary); within each task type the sample was randomly selected. The use of generative AI by the participants was not allowed.

### *3.2 Scoring criteria and process*

Students’ written responses were scored by trained raters on a standardized rubric of (non-linguistic) performance criteria focused on domain-related content, and individual aspects of performance such as comprehensibility, coherence of argumentation, clear conclusions, the number of sources cited, and the number of specific arguments used. Each response was scored by four raters recruited within the CORE project. Below is the full list of the scoring criteria indicating which of the task type they pertain to (fundamental, practical, or transdisciplinary), including rating scales for each (Table 2).

Criteria applicable for all task types (fundamental, practical, transdisciplinary):

$C_1$: Was the task taken seriously? (0–1)
$C_2$: Number of comprehensible arguments (0–2)
$C_3$: Coherence of economic argumentation (0–3)
$C_4$: Statement reaches a clear conclusion (0–1)
$C_5$: Information filtering quality (0–1)
$C_6$: Statement references the problem situation (0–1)
$C_7$: Number of sources with traceable references (0–4)
$C_8$: Number of sources without traceable references (0+)

Criteria applicable only for the task types practical and transdisciplinary:

$C_9$: Balanced pro/contra argumentation (0–1)

Criteria applicable only for the task type transdisciplinary:

$C_{10}$: Weighing of social consequences
$C_{11}$: Weighing of infrastructural consequences

The overall performance scores for each task for each participant were calculated using weighted scores on individual criteria, to produce total scores between 0.0 (lowest performance) and 1.0 (highest performance).

Among the (non-linguistic) criteria listed above, we hypothesize that the linguistic features we selected are the most relevant for the following four criteria: $C_3$: Coherence of economic argumentation (for all task types); $C_9$: Balanced pro/contra argumentation (for the task types practical and transdisciplinary); $C_{10}$: Weighing of social consequences; and $C_{11}$: Weighing of infrastructural consequences (for the task type transdisciplinary).

### *3.3 Qualitative analysis*

The qualitative linguistic analysis evaluated 100 response texts from the task “Start-up” in economics. Two trained linguists independently annotated students’ responses for the linguistic features in the relevant semantic-functional domains based on the description of the features in Section 2.3 above. They then compared their analyses and produced a final version by consensus. A third linguist checked the results for incorrect analyses. The consensus version, served as the basis for further qualitative and quantitative analysis together with the non-linguistic performance data (see Section 3.2 above).

### *3.4 Quantitative analysis*

The quantitative analysis evaluated the same 100 annotated responses (out of a total of 205 in this measurement phase) from the task “Start-up” in economics based on Pearson ($r$) and Spearman ($\rho$) correlation tests (Pearson, 1895; Spearman, 1904). It checked for whether the frequency of each linguistic feature correlates with the raters’ scores. It calculated correlations between the scoring of students’ responses by raters and the occurrence of the linguistic features presented in Section 2.3. The correlations were calculated separately for the three task types (fundamental, practical and transdisciplinary).

## **4. Qualitative analysis of students’ responses selected according to raters’ scoring**

The qualitative analysis was based on a random sample of 100 texts equally distributed between three task types of fundamental, practical and transdisciplinary (see Section 3.1). Each of the texts was annotated for the features presented in Section 2.3 and compared with the aggregate scores by the raters from economics. For our qualitative comparative analysis, we selected parts of the text corpus along the three groups of high-level scores (aggregate values between 1 and 0.75), mid-level (values between 0.65 and 0.55) and low-level scores (0.40 and lower) for detecting systematic differences in the use of the selected features across the three score levels and in combination with the three task types. From among these texts, nine example texts were selected for a detailed qualitative analysis (see Sections 4.1 through 4.3 below). The most important factors for comparing the use of features with the scoring results turned out to be (i) the variation among the features used rather than their frequencies alone, and (ii) the patterns in which these features were combined into a coherent argumentative text. Differences in these two factors will be illustrated when comparing the example texts of the group scored high-level and the groups scored mid-level and low-level. What is remarkable is that there are no clear differences between task types (fundamental, practical and transdisciplinary) within the individual scoring groups. In addition, a small number of texts showed an alternative way of creating argumentative coherence using lexical rather than grammatical means. Since such texts contradict our hypothesis, it is important to also discuss one of them from the top-level group for showing how such a result can be achieved with a focus on different linguistic means.

The presentation of these results is organized in three subsections, each representing one scoring group: high-level scores in Section 4.1, mid-level scores in Section 4.2 and low-level scores in Section 4.3. A short summary follows in Section 4.4. In Section 4.1, four texts are analyzed, one from each task type plus one of the rare examples where textual coherence is achieved mainly through lexical means. Section 4.2 presents three texts, one for each task type. Finally, Section 4.3 only presents two texts because many of the texts in the corpus were too short for a comparative qualitative analysis.

Before starting with the analysis, three more general remarks need to be added. (i) The texts are presented in their original form, including grammatical and spelling mistakes, which we did not consider in our analysis given that the students only had 20 minutes to complete the tasks. (ii) Some output texts included website links. We deleted them, leaving only [https://…] for indicating their presence in the text. All references to newspapers and other sources were redacted. (iii) The translations are based on DeepL free version with some adaptations.

## *4.1 Top-level scores*

Most example texts scored as top-level were characterized by a comparatively large number of grammatical markers. What was characteristic of this set of task responses was that in most cases the variety among the types of features used, and the combinatorial patterns of their use, in particular the combination of conjunctions with others type of features, seemed more relevant than frequencies alone. For the sake of brevity, we sometimes will summarize modality, irrealis/mood and evidentiality under the heading of clause-internal markers, in contrast to conjunctions, which operate across clauses and therefore are referred to here as clause-external markers. These usages of features are illustrated by an example from each task type. In addition, a fourth example from the transdisciplinary task type shows how lexical means can also be used for creating similar effects of high argumentative cohesion.

### Text 1: Fundamental, top score (aggregated total score: 0.77)

Standortwahl Trans-Wrap Die Zahl der weltweiten Organtransplantationen steigt. Dennoch{CONJ.ADV.CONCESS} gibt drei Herausforderungen, die angegangen werden müssen{MOD.DEONT}: Spender-Empfänger-Zuordnung, Mangel an verfügbaren Organen und Lebens- und Funktionsdauer der transplantierten Organe. (2. Quelle) Deshalb{CONJ.ADV.EXPL} ist es für unsere Firma besonders wichtig bei der Standortwahl auf vor allem die Faktoren Patientennähe, die Lage, die DSL-Verfügbarkeit und die Infrastruktur zu achten. (3. Quelle) Wir sollten{MOD.DEONT}{IRR} nahe an gut angebundenen Städten unseren Standort planen, [damit{CONJ.PURP1} die Transplantation schnell ablaufen kann{MOD.OTHER} und unsere Patienten nicht lang auf Ihre Spenderorgane warten müssen{MOD.OTHER}.] Zudem sollte{MOD.DEONT}{IRR} auf eine gute Internetanbindung geachtet werden, [da{CONJ.EXPL} die Transplantatieonsaufträge ungeplant eingehen und eine schnelle Bearebitung benötigen.] Auch die behördliche Auflagen dürfen{MOD.DEONT} nicht vernachlässigt werden, [da{CONJ.EXPL} eine solches Bauvorhaben behördlich genämigt werden muss{MOD.DEONT/OTHER}] Denn dadruch{CONJ.ADV.EXPL} dass Organspenden schnell und zu jeder nur denklichen Zeit ausgeführt werden müssen{MOD.DEONT}, ist es besonders wichtig, dass es zu keinen Streitigkeiten mit Nachbern (Familien, Siedlungen, co.), durch verursachten Lärm in der Nacht und am Tag, kommt. (4. Quelle) Es sollte{MOD.DEONT}{IRR} also besonders auf das Kriterium ökologisch-geografische Analyse geachtet werden. Wir müssen{MOD.DEONT} es schaffen einen Standort zu finden, der vor allem durch eine gute Infrastruktur gut angebunden ist und wir unseren Patienten eine schnelle und zuverlässige Transplantation bieten können{MOD.OTHER}. (1. und 3. Quelle)

*Translation:* Trans-Wrap Site Selection: The number of organ transplants worldwide is rising. Nevertheless, there are three challenges that must be addressed: donor-recipient matching, the shortage of available organs, and the lifespan and functional longevity of transplanted organs. ($2^{nd}$ source) That is why it is particularly important for our company to focus primarily on factors such as proximity to patients, location, DSL availability, and infrastructure when selecting a site. ($3^{rd}$ source) We should plan our location near cities with good transportation links so that transplants can proceed quickly and our patients do not have to wait long for their donor organs. In addition, it is important to ensure a reliable internet connection, as transplant requests come in unexpectedly and require prompt processing. Regulatory requirements must also not be overlooked, as such a construction project must be approved by the authorities. Since organ donations must be carried out quickly and at any time of day or night, it is particularly important to avoid disputes with neighbors (families, residential communities, etc.) caused by noise at night and during the day. ($4^{th}$ source) Therefore, special attention should be paid to the criterion of ecological-geographical analysis. We must find a location that is well-connected, primarily through good infrastructure, so that we can offer our patients a fast and reliable transplant ($1^{st}$ and $3^{rd}$ sources).

Text 1 stands out not only because of the comparatively high number of grammatical markers in general, but also because of the variety of types of markers and the integrative way in which they are used. Out of the six conjunctions, only *da* ‘because’ is used twice. The others are *dennoch* ‘nevertheless, however’, *deshalb* ‘therefore’, *damit* ‘so that’, and *dadurch* ‘owing to, since’. Even in the case of clause-internal markers, there are still four types of modal verbs out of a total number of eleven instances (*müssen* ‘must’, *sollen* ‘shall’, *können* ‘can’ and *dürfen* ‘may, be allowed to’).

The different types of markers are well integrated into the patterns in which the cohesion between statements is expressed by the conjunctions with their semantics, while the clause-internal markers express the epistemic status of the proposition in terms of modality and irrealis/mood. To pave the way for these patterns, the text starts with an outline of the overall situation in the business of organ transplantation and introduces the main issues of relevance with *deshalb* ‘therefore‘ (‘Therefore it is particularly important for our company to focus primarily on factors such as proximity to patients, location, DSL availability, and infrastructure.’). What follows are facets of these overall issues explicated using combinations of conjunctions and clause-internal markers. The first pattern concerns careful selection of a suitable location. It starts with a modal construction (*wir sollten* ‘we should’ in ‘we should plan our location near cities ...’), continued by a purpose clause consisting of two statements, each of them marked by a modal verb: ‘so that (*damit*) transplants can (*kann*) proceed quickly and our patients do not have to (*müssen*) wait long for their donor organs’). The next two sentences continue this pattern by introducing additional factors concerning location. In each case, a new factor is introduced in combination with a modal verb, followed by the conjunction *da* ‘because’ for informing the reader about the relevant motivations.

Thus, text 1 is an example of how a variety of markers from multiple domains can be skillfully combined into a hierarchically complex and coherent web of argumentation.

### Text 2: Practical, top score (aggregated total score: 0.83)

Einen neuen Standort nach einen Firmenumzug zu finden, der allen Anforderungen gerecht wird, ist nie besonders leicht. Daher{CONJ.ADV.EXPL} sollten{MOD.DEONT}{IRR} im Vorhinein die wichtigsten Punkte herausgearbeitet werden die am ehesten umgesetzt werden sollten{MOD.DEONT}{IRR}. Bei Trans-Wrap haben wir uns dabei auf die Kostenminimierung geeinigt und haben daher{CONJ.ADV.EXPL} die zwei Hauptkostenfaktoren herausgearbeitet - einerseits die hohen Energiekosten die 45% ausmachen, sowie die Personalkosten der fünfzehn Spezialingenieure die ebenfalls 45% Anteil haben. Am leichtesten lassen sich die Energiekosten reduzieren, [indem{CONJ.MEANS} die Bundesländer mit den billigsten Strompreisen in Betracht gezogen werden,] laut dem Verivox Vergleichsportal wären{IRR} das Bremen, das Saarland oder Bayern. [Um{CONJ.PURP1} das Problem mit den hohen Personalkosten anhand einer Standortsveränderung zu lösen] ist etwas anspruchsvoller, aber{CONJ.ADV.ADVRS} möglich. Dazu würden{IRR} wir empfehlen einen Ort auszuwählen, wo die Lebenserhaltungskosten relativ niedrig sind, [wodurch{CONJ.WH.MEANS} eventuelle Gehaltskürzungen vorgenommen werden können{MOD.EPIST/OTHER}, ]die durch die geringeren Alltagskosten aber{CONJ.ADV.ADVRS} für die Arbeitnehmer nicht ins Gewicht fallen. [Um{CONJ.PURP1} die vorher gefilterten Bundesländer nicht zu vernachlässigen,] suchen wir uns aus den dreien das aus, wo es sich am billigsten lebt, was laut einem Beitrag der Tagesschau dem Saarland entspricht, [wodurch{CONJ.WH.EXPL} die endgültige Standortwahl auch auf dieses Bundesland fallen sollte{MOD.DEONT}{IRR}.]

*Translation*: Finding a new location after a company relocation that meets all requirements is never particularly easy. Therefore, the most important points that are most likely to be implemented should be identified in advance. At Trans-Wrap, we agreed on minimizing costs and therefore identified the two main cost factors—on the one hand, high energy costs, which account for 45 percent, and on the other, the personnel costs for the fifteen specialist engineers, which also account for 45 percent. The easiest way to reduce energy costs is to consider the federal states with the lowest electricity prices; according to the Verivox comparison portal, these would be Bremen, Saarland, or Bavaria. To solve the problem of high personnel costs by relocating is somewhat more challenging, but possible. To this end, we would recommend choosing a location where the cost of living is relatively low, which would allow for potential salary cuts that wouldn’t however be a significant burden for employees due to the lower daily living expenses. In order not to neglect the federal states we filtered out earlier, we’ll choose the one among the three where the cost of living is lowest—which, according to a report on *Tagesschau*, is the Saarland—therefore, our final choice of location should also be this federal state.

Text 2 also uses a considerable number of markers but the distribution between the conjunctions and clause-internal markers is different. There are more instances of conjunctions (nine in total, covering five different functions: *wodurch* ‘whereby’, *daher* ‘therefore’, *um zu* ‘in order to’, *aber* ‘but, however’ and *indem* ‘by ...ing’) and clause-internal markers (six instances represented by *sollten* ‘should’, *wären* ‘would be’, *würden* ‘would’ and *können* ‘can’).

Despite differences in distribution, the structure and the pattern of integrating different categories of markers remains similar to the fundamental type text above. There is a short outline of the overall situation, highlighting minimizing the costs as the main issue, with energy and personnel costs as two main factors. The issue of minimizing energy costs is addressed by using the conjunction *indem* ‘by …ing’ for presenting the means by which this can be achieved (‘The easiest way to reduce energy costs is by considering the federal states with the lowest electricity prices.’), followed by a clause marked by the irrealis form *wären* of the copula verb *sein* ‘to be’, which could be interpreted as either hypothetical or indirect evidential (second-hand information reported based on an external source).

Of particular interest is the passage about personnel costs, which is previously described as being more complex than just mentioning the means for achieving that goal. This is reflected in the hierarchically multilevel syntactic combination of conjunctions with clause-internal markers. First, the recommendation is marked by an irrealis form (*würden wir empfehlen* ‘we would recommend’), followed by the description of a suitable location expressed by a relative clause. The relative clause itself consists of an unmarked description (‘where the cost of living is relatively low’) and integrates another means-clause marked by *wodurch* ‘whereby’, additionally modified by an epistemic modal verb (*können* ‘can’) translated as ‘which would allow for potential salary cuts that wouldn’t be a significant burden’. Finally, the noun *Gehaltskürzungen* ‘salary cuts’ is modified by yet another relative clause which includes the conjunction *aber* ‘but, however’ in the function of an adversative marker. This last relative clause can be translated into English as ‘that wouldn’t however be a significant burden for employees due to the lower daily living expenses’.

The final passage offers a summary which again is syntactically complex, containing two conjunctions (*um zu* ‘in order to’, *wodurch* ‘whereby’) and the modal verb *sollte* ‘should’ with its contextually possible interpretations as either deontic modality or hypotheticality.

Thus, text 2 is another example of how skillfully combining different types of markers creates a coherent argument.

### Text 3: Transdisciplinary, top score (aggregated total score: 0.76)

[Da{CONJ.EXPL} geplant ist,] das gesamte Personalteam mitumziehen zu lassen, bei der Versetzung des Standortes von Trans-Wraps, gibt es einige soziale und infrastrukturelle Aspekte zu beachten. [Damit{CONJ.PURP1} die Mitarbeiter und Mitarbeiterinnen mit ihren Familien bereite sind, mitumzuziehen,] ist die Standortwahl des Startups enorm wichtig. Es muss{MOD.DEONT} ein Ort gewählt werden, an dem das Personal Wohnraum in ihrem Budget findet. Nach dem Artikel vom Focus sei{EVID.INDIR} der Wohnraum in Nordrhein-Westfalen besonders niedrig im Vergleich zu anderen Städten in Deutschland. Dazu bietet der Ruhrpott sehr gute Anbindungen, [wodurch{CONJ.WH.MEANS} ein angenehmer Arbeitsweg garantiert ist.} Auch sollte{MOD.DEONT}{IRR} der neue Standort attraktiv für Familien sein, [damit{CONJ.PURP1} das Personal mit ihren Familien zusammen umziehen werden.] Nach dem Artikel von Capital sei{EVID.INDIR} gerade in der Umgebung von Köln dies gegeben. Dort gibt es durch die Nähe der vielen Grostädte enorm viele verschiedene Angebote für Kinder und Familien. Auch sind genügend Kitas, Grundschulen und weiterführende Schulen vorhanden. Eine gute Standortwahl wäre{IRR} daher{CONJ.ADV.EXPL} der Ruhrpott, Nähe Köln.

*Translation:* Since the plan is to have the entire staff relocate along with the company as Trans-Wraps moves to a new location, there are several social and infrastructural factors to consider. To ensure that employees and their families are willing to relocate, the startup’s choice of location is extremely important. A location must be chosen where staff can find housing that fits their budget. According to the article in *Focus*, housing prices in North Rhine-Westphalia are particularly low compared to other cities in Germany. In addition, the Ruhr region offers excellent transportation links, ensuring a pleasant commute. The new location should also be attractive to families so that employees will relocate there with their families. According to the article in *Capital,* this is particularly true in the Cologne area. Due to the closeness of many major cities, there is an enormous variety of activities for children and families. There are also plenty of daycare centers, elementary schools, and secondary schools. A good choice of location would therefore be the Ruhr region, near Cologne.

Text 3 is shorter than the previous two texts but it still contains five conjunctions: *damit* ‘so that’ (two instances), *da* ‘because’, *wodurch* ‘whereby’, *daher* ‘therefore’, and five markers at the clause level: *sei* subjunctive I of *sein* ‘to be’ (two instances), *muss* ‘must’, *sollte* ‘should’, and *wäre* the irrealis of *sein* ‘to be’. As with the other two examples, the text first presents the overall situation before focusing on the choice of location as its main topic. This is then discussed in terms of the two factors, affordable housing and attractiveness for the employees’ families. Both topics are then presented separately using a pattern combining conjunctions and clause-internal markers. What is remarkable is that each of these two subtopics is introduced with a deontic modal: (i) *muss* ‘must’ in the clause ‘a location must be chosen where staff can find housing that fits their budget’, and *sollte* ‘should’ in the clause ‘the new location should also be attractive to families’. Following that, the writer presents two sources of information they relied on to justify their claims marking the relevant clauses with *sei* the subjunctive of the copula verb ‘to be’, indicating that their content is reported information based on an external source (indirect evidentiality).

The parallel use of modals for introducing subtopics adds structural coherence to the overall argumentation.

## Text 4: Transdisciplinary, top score (aggregated total score: 0.75)

[https://] Angaben zum Unternehmen bzw. Betrieb Die Auswahl des optimalen Standorts für Trans-Wrap erfordert eine ausgewogene Berücksichtigung zentraler sozialer, infrastruktureller und ökonomischer Kriterien. Im sozialen Kontext ist die Verfügbarkeit von qualitativ hochwertigem Bildungswesen und Gesundheitsversorgung von entscheidender Bedeutung. Ein Standort, der die Lebensqualität für die Mitarbeiter und ihre Familien verbessert, trägt dazu bei, die Arbeitsmotivation und -zufriedenheit zu stärken. Die Infrastruktur spielt eine Schlüsselrolle, insbesondere die Erreichbarkeit des Standorts und die vorhandene Nahversorgung. Ein gut angebundener Standort erleichtert nicht nur die Arbeitswege, sondern fördert auch{CONJ.BIPART} eine effiziente Logistik und verbessert die allgemeine Lebensqualität der Mitarbeiter. Ökonomische berlegungen beinhalten die Kostenstrukturen sowie potenzielle Fördermittel. Ein Standort mit wirtschaftlich vorteilhaften Rahmenbedingungen kann{MOD.EPIST/OTHER} die Rentabilität des Unternehmens positiv beeinflussen. Die Herausforderung besteht darin, einen Standort zu wählen, der nicht nur ökonomisch rentabel ist, sondern auch{CONJ.BIPART} die sozialen Bedürfnisse der Mitarbeiter erfüllt und eine effiziente Infrastruktur bietet. Dieser integrative Ansatz ist entscheidend, [um{CONJ.PURP1} langfristig eine gesunde Arbeitsumgebung zu schaffen und gleichzeitig den unternehmerischen Erfolg von Trans-Wrap zu gewährleisten.]

*Translation*: Information about the company or business: Selecting the optimal location for Trans-Wrap requires a balanced consideration of key social, infrastructural, and economic criteria. In the social context, the availability of high-quality education and health care is of crucial importance. A location that improves the quality of life for employees and their families helps boost motivation and job satisfaction. Infrastructure plays a key role, particularly the location’s accessibility and the availability of goods and services. A well-connected location not only makes commuting easier but also promotes efficient logistics and improves the overall quality of life for employees. Economic considerations include cost structures and potential funding sources. A location with economically favorable conditions can have a positive impact on the company’s profitability. The challenge lies in selecting a location that is not only economically viable but also meets the social needs of employees and offers an efficient infrastructure. This integrated approach is crucial for creating a healthy work environment in the long term while simultaneously ensuring the business success of Trans-Wrap.

Text 4 differs from the previous three texts in the relatively small number of grammatical markers (one marker of epistemic modality *kann* ‘can’ and three conjunctions, the purpose marker *um zu* ‘in order to’ and two instances of the bipartite conjunction *nicht nur ... sondern auch* ‘not only … but also’).

In this text argumentative coherence is achieved primarily through two lexicon-based strategies: (i) the use of lexical items which are semantically related (e.g. through associative semantic networks) and (ii) the use of lexical items whose semantics entails the semantics of certain grammatical markers, and sometimes reinforces it, constructing meaning through a combination of those means. An example would be the expression of a causal relation between A and B by using verbs with the relevant semantics such as A *causes* B or expressing a high degree of obligation (the meaning of deontic modal verbs) through a combination of lexical items such as *it is important that X* (for equivalent German examples, see below).

The text first introduces social, infrastructural and economic criteria as the main domains of interest for the problem of relocation. These key domains are mentioned again using the following expressions: *Im sozialen Kontext* ‘in the social context’, *die Infrastruktur* ‘infrastructure’ and *ökonomische [Ü]berlegungen* ‘economic considerations’. After that, additional, semantically associated subdomains are mentioned under each of these headings. For the first heading of ‘social context’, the semantically associated nouns are *Bildungswesen* ‘education’, *Gesundheitsversorgung* ‘health care’ and *Lebensqualität* ‘quality of life’. The other strategy for enhancing cohesion through lexical means is by using certain lexical items that entail the meanings that can also be expressed by the grammatical markers from our focus domains. This is illustrated by the following three examples: (i) The expression *ist ... von entscheidender Bedeutung* ‘is of crucial importance’ includes the deontic modal meaning of high necessity/obligation. (ii) Similarly, the use of the lexical expression *spielt eine Schlüsselrolle* ‘plays a key role’ emphasizes a high degree of necessity/obligation. Finally, the construction *trägt dazu bei* ‘contributes to’ uses a combination of lexical means to express a causal relation between the statements ‘improves the quality of life for employees and their families’ and ‘helps boost motivation and job satisfaction’. A similar relation could also be established by using the relevant grammatical feature, a conjunction such as *because* as a marker of reason in the sentence ‘Motivation and job satisfaction are boosted **because** the location improves the quality of life for employees and their families.’.

Despite mainly relying on lexical means to create argumentative coherence, some grammatical markers can also be found in this text. We only discuss the case of how the two instances of the bipartite conjunction *nicht nur ... sondern auch* ‘not only … but also’ are used as part of the general strategy of using lexical expressions for creating an argumentative text. The function of this particular conjunction is to link two (or more, see below) statements indicating they are equally valid although they are associated with different perspectives. In the first instance, these two perspectives are those of the employees and the company. The first statement of ‘well-connected location makes commuting easier’ takes the workers’ perspective, while the statement

‘promotes efficient logistics’ is concerned with the company’s perspective. In its second occurrence, this form is used to enumerate not two but three different propositions and their associated perspectives, in the multiple clause construction ‘not only X but also Y and Z’. A closer look at the three elements in X, Y and Z shows that they correspond to the three factors mentioned at the very beginning of the text, namely economy, social needs and infrastructure. As already mentioned, part of the semantics of this construction is to assign different propositions and their underlying perspectives more or less equal weight. In this sentence the three criteria are associated with different perspectives in that the economic criterion reflects the company’s point of view, the social needs that of the workers’, and the infrastructural factors could be viewed from both perspectives.

Finally, the use of bipartite constructions may additionally be motivated by the transdisciplinary task type, which explicitly calls for considering and comparing different perspectives. It could be that this type of conjunction with its intrinsic comparative structure is particularly suitable for this and was thus selected here by the writer who otherwise prefers to rely on lexical means to create argumentative structure.

*Summary*: Texts 1 to 3 are characterized not only by the relatively high frequency of the relevant grammatical markers but also by their usage patterns of integrating extra-clausal and intra-clausal markers. In this context, the extra-linguistic features can be hierarchically embedded into several syntactic layers (most prominently in text 2). The repeated use of the same feature, in this case modal verbs for introducing subtopics in text 3, is another strategy for enhancing structural coherence of the text. Finally, text 4 shows that detailed and coherent argumentative coherence and structural depth can be achieved relying on mostly lexical means. Towards the end of this text, lexical means were combined with grammatical markers, indicating that the two strategies are not mutually exclusive, particularly in the case of bipartite constructions as a means for comparing different perspectives.

## *4.2 Mid-level scores*

In this section, we present an example text for each of the three task types and look at the frequencies and variation among the features used as well as the presence and the properties of their combinatorial patterns.

**Text 5: Fundamental, mid-level (aggregated total score: 0.56)**

Es gibt verschiedene ökonomische Kriterien, die bei der Standortwahl beachtet werden müssen{MOD.DEONT}. So sollte{MOD.DEONT}{IRR} man überlegen, in welches Bundesland man das Unternehmen verlegen sollte{MOD.DEONT}{IRR}. [Da{CONJ.EXPL} davon auszugehen,] dass man dagegen nichts unternehmen kann{MOD.OTHER}, sollte{MOD.DEONT}{IRR} man über anderweitige Vergünstigungen nachdenken. So gibt es beispielsweise einen kommunenspezifischen Hebesatz [durch{CONJ.MEANS} den jährlich tausende Euro gespart werden.] [Je niedriger der Hebesatz ist,] [umso{CONJ.BIPART} weniger Gewerbesteuern sind abzuführen.] In Brandenburg, Mecklenburg-Vorpommern und Schleswig-Holstein findet man die meisten niedrigen Hebesätze. Vielleicht kann{MOD.OTHER} man ja über einen Standortwechsel in eines dieser Bundesländer nachdenken. [Da{CONJ.EXPL} man glücklicherweise nicht auf Laufkundschaft angewiesen ist,] spielt es auch keine Rolle, dass diese Bundesländer keine hohe Bevölkerungsrate vorzuweisen haben. Weitere ökonomische Kriterien sind Arbeitsmarktbedingungen. So muss{MOD.DEONT} man schauen, dass der neue Standort auch attraktiv für die Mitarbeiter ist ,und dass man an diesem Standort qualifizierte Arbeitskräfte findet. Darüber hinaus muss{MOD.DEONT} man auf eine gute Infrastruktur achten. So sollten{MOD.DEONT}{IRR} Verkehrswege, Telekommunikation und eine günstige Energieversorgung vorhanden sein. [Da{CONJ.EXPL} man einen sehr hohen Energieverbrauch hat,] spielt letzteres eine sehr wichtige Rolle bei der Standortwahl.

*Translation*: There are various economic criteria that must be considered when selecting a location. For example, one should consider which federal state to relocate the business to. Since it’s safe to assume that nothing can be done against this, one should consider other incentives. For example, there is a municipality-specific tax rate through which thousands of euros can be saved annually. The lower the tax factor, the less trade tax is due. In Brandenburg, Mecklenburg-Western Pomerania, and Schleswig-Holstein one finds most of the lowest assessment rates. Perhaps one may consider relocating to one of these states. Since, fortunately, we are not reliant on walk-in customers, it does not matter that these states do not have high population densities. Other economic criteria include labor market conditions. Therefore, we must ensure that the new location is also attractive to employees and that we can find qualified workforce there In addition, one must keep an eye on a good infrastructure. This means that transportation networks, telecommunications, and an affordable energy supply should be in place. Since energy consumption is very high, this plays a very important role in the selection of a location.

Text 5 contains four conjunctions and nine clause-internal modal markers. The conjunction *da* ‘because’ is used three times, the only other clausal linker is the bipartite comparative conjunction *je ... umso* similar to the English definite article plus comparative of the adjective construction (*the more the merrier*) as in the above translation: ‘the lower the tax factor, the less trade tax is due’ (cf. also feature 24). The clause-internal markers attested are the modal verbs *müssen* ‘must’ (three instances), *können* ‘can’ (two instances) and *sollte* ‘should’ (four instances).

Although text 5 also makes use of a significant number of grammatical markers, notably these forms are used in a less integrative way than in the highly scored texts above. The author basically lists short arguments one after another and does not elaborate on them. Right at the beginning, we find three instances of modal verbs, starting with *müssen* ‘must’ in the relative clause in the first sentence. In the following sentence we find two instances of *sollte* ‘should’, one in the main, the other in the subordinate clause. This use of modal verbs continues throughout the whole text, e.g. in *Darüber hinaus **muss** man auf eine gute Infrastruktur achten* ‘In addition, one **must** keep an eye on a good infrastructure.’. The only passage in which a conjunction is used in combination with two modal markers for creating argumentative coherence is found in the following sentence: ***Da** davon auszugehen* [*ist*]*, dass man dagegen nichts unternehmen **kann**, **sollte** man über anderweitige Vergünstigungen nachdenken.*

‘**Since** it is safe to assume that nothing **can** be done against this, one **should** consider other incentives.’. Further coherence is created by the use of the demonstrative *so* ‘thus’ in a conjunction-like function between this and the following clause.

### Text 6: Practical, mid-level (aggregated total score: 0.62)

Die zwei gröten Kostenfaktoren für Trans-Wrap sind die Energie- und Personalkosten. Deshalb{CONJ.ADV.EXPL} ist es zuerst wichtig, die Entwicklung der Energiepreise in Deutschland zu betrachten. [Auch wenn{CONCESS} die letzten zwei Jahre die Energiepreise sehr hoch waren{HYP.RLS},] prognostiziert eine Analyse des [NAME EINER WEBSITE] einen Rückgang der Strompreise in Teilen Deutschlands, wie [ZEITUNGSNAME] berichtet. Bei der Standortwahl könnten{MOD.OTHER}}{\IRR} diese Orte in Deutschland also dringend in Betracht gezogen werden. Gleichzeitig könnte{MOD.OTHER}{\IRR} man davon ausgehen, dass das im letzten Jahr beschlossene Strompreispaket der Regierung für die Industrie, aufgrund von heftiger Kritik der Industrie nochmals erweitert wird, was sich auch preissenkend auf die Strompreise auswirken wird. Der zweite Faktor der Personalkosten könnte{MOD.EPIST}{\IRR} vor allem durch einen Anstieg des Mindestlohns im Januar 2024 und einen weitern Anstieg im Januar 2025 bedingt werden, über genaue Bedingungen berichtet die [ZEITUNGSNAME]. Um{[CONJ.PURP1} wegen des allgemeinen Fachkräftemangels in Deutschland das Unternehmen Trans-Wrap weiter attraktiv für Arbeitnehmer zu gestalten,] muss{MOD.DEONT} sich der Lohn deutlich vom Mindestlohn abgrenzen.

*Translation*: The two biggest cost factors for Trans-Wrap are energy and labor costs. That is why it is important to first examine trends in energy prices in Germany. Even though energy prices have been very high over the past two years, an analysis by [NAME OF A WEBSITE] predicts a decline in electricity prices in parts of Germany, as reported by [NAME OF A NEWSPAPER]. When selecting a location, these places in Germany may therefore be given serious consideration. At the same time, it is reasonable to assume that the government’s electricity price package for industry that was adopted last year will be expanded once again in response to fierce criticism from the industry, which will also show effects of lowering electricity prices. The second factor of labor costs could be primarily due to an increase in the minimum wage in January 2024 and a further increase in January 2025; details are reported in [NAME OF A NEWSPAPER]. To ensure that Trans-Wrap remains an attractive employer in the face of the general shortage of skilled workers in Germany, its salaries must be significantly higher than the minimum wage.

Text 6 includes three different conjunctions (*deshalb* ‘therefore’, *auch wenn* ‘although, even though’, *um zu* ‘in order to’) and five clause-internal markers (three instances of the modal verb *können* ‘can’ in the function of MOD.OTHER, one instance of deontic *müssen* ‘must’ and one instance of *waren* ‘were’ in the function of realis in a concessive clause).

The number of grammatical markers is lower than in text 5 but the way in which they are used is similar. Only the initial passage differs in terms of coherence. The mention of the two biggest cost factors in the first sentence (energy and personnel) is linked by the adverbial conjunction *deshalb* ‘therefore’ to motivate why it is necessary to examine energy prices. The sentence that follows is remarkable because the reason for why this is important is expressed by a concessive construction. The commonly held belief that doing this is pointless because energy costs are generally high in Germany is contradicted by the use of a concessive clause (*auch wenn* ‘although, even though’) and that contradiction is further enhanced by the presence of the indicative realis form of the verb (*waren* ‘were’) in the main clause, which presents the information that energy prices are low in certain parts of Germany as a fact that makes examining this worthwhile. The availability of that option is explicitly pointed out by the use of the modal form *könnte* ‘could’ (the subjunctive II of *kann* ‘can’) in the following sentence.

After this highly coherent passage, the remaining text lists various statements related to cost reduction, which are only loosely connected through grammatical means. Two of them are introduced by the modality marker *könnte* ‘could’. Finally, the last argument starts with a purpose clause (*um zu* ‘in order to’: ‘in order to ensure that Trans-Wrap remains an attractive employer…’) followed by the deontic modal verb *muss* ‘must’, emphasizing the necessity for the salaries to be significantly higher than average. The fact that this last measure may contradict the overall aim of cost reduction may be the reason behind choosing *muss* ‘must’, the strongest grammatical marker for expressing necessity/obligation. However, this may also be a case of overinterpretation on our part.

### Text 7: Transdisciplinary, mid-level (aggregated total score: 0.55)

Zu den relevanten sozialen Faktoren zählt unter anderem die politische Situation. Mitarbeiter müssen{MOD.DEONT} sich in ihrem persönlichen und Arbeitsumfeld wohl fühlen. Darüber hinaus muss{MOD.DEONT} der Standort eine hohe Lebensqualität aufweisen, die vor allem durch öffentliche Sicherheit, Jobsicherheit, Freizeitangebot, kulturelle Angebot und bildungstechnische Angebot gewährleistet wird. Erstens sollte{MOD.DEONT} der Standort wenig bis gar keine Kriminalität aufweisen, vor allem nicht solche die in öffentlichen Räumen stattfindet. Darüber hinaus sollte{MOD.DEONT} ein groes, abwechslungsreiche, sowohl passives als auch aktives Freizeitangebot bestehen. Darunter zählen Möglichkeiten wie Sport (Schwimmbäder, Stadien, Trails, Wanderrouten,...). Auch sollte{MOD.DEONT} ein starkes kulturelles Angebot bestehend aus Museen, historischen Gebäuden und weiteren Dingen bestehen. Besonders für Mitarbeit mit Kind ist der Aspekt des Bildungsangebots. Es sollte{MOD.DEONT} eine ausreichende Verfügbarkeit von Kindergarten-, Grundschul- und Gymnasial-/Realschulplätze vorliegen, sowie weitere Angebote wie Sprachschulen. Nicht zuletzt sollte{MOD.DEONT} das Preisniveau mit den Gehältern übereinstimmen, ¢sodass{CONJ.PURP2} ein grundlegender Lebensstandard gesichert ist.]

*Translation*: One of the relevant social factors is the political situation. Employees must feel comfortable in both their personal and work environments. In addition, the location must offer a high quality of life, which is ensured primarily by public safety, job security, recreational opportunities, cultural offerings, and educational opportunities. First, the location should have little to no crime, especially crime that occurs in public spaces. In addition, there should be a wide and varied range of both passive and active recreational activities. These include opportunities such as sports (swimming pools, stadiums, trails, hiking routes, etc.). There should also be a robust cultural scene consisting of museums, historic buildings, and other attractions. Of particular importance for employees with children is the availability of educational opportunities.

> There should be sufficient availability of spots in preschools, elementary schools, and high schools (Gymnasium and Realschule), as well as other options such as language schools. Last but not least, the costs of living should be in line with salaries to ensure basic standards of living.

Text 7 is characterized by the frequent use of only two modal forms in seven instances and a single conjunction. The modal verb *müssen* ‘must’ occurs twice, the verb *sollte* ‘should’ no less than five times. The conjunction *so dass* ‘so that’ towards the end of the text marks a consecutive semantic relation between clauses.

What stands out when reading this text is its lack of coherence. The initial sentence could be interpreted as a kind of framework for integrating the relevant criteria, i.e. social factors, one of which is the political situation. However, what follows is a listing of various criteria which are only loosely connected to different social factors. Most of the statements mentioning these criteria are marked by one of the above two types of deontic modality markers but it remains unclear why some of them are marked as obligations with *müssen* ‘must’, while others only as recommendations with *sollte* ‘should’. Finally, the consecutive conjunction in the last sentence is simply used in connection with another criterion (‘the cost of living should be in line with salaries’) without creating any overarching conclusive argument that brings all the criteria together once again.

*Summary*: The combinatorial pattern of clause-external and clause-internal markers is still used but mostly in a more limited way, producing small but coherent units of coherent argumentation which are added one after the other with limited grammatically marked coherence between them (cf. texts 5 and 6). One exception of a more complex web of using clause-external and clause-internal markers is observed in the initial passage of text 6. However, there are also examples within the group of mid-level texts in which combinatorial patterns are rare if not non-existent. A good example is text 7. The same text can also be taken as an illustration for how frequency of use of the features matters. While the number of instances with grammatical markers is not necessarily smaller in the texts of this section, what matters is the degree of variation between them. In text 7, the same modal form *sollte* ‘should’ is used five times without being integrated into a more coherent pattern. This repetitive use of tokens of the same marker is not limited to clause-internal markers. See Mehler et al. (2026: 133) for a similar example of the repeated use of the same conjunction *da* ‘because’, with similarly limited effect on the overall coherence of the text.

## *4.3 Low-level scores*

In this section, we only present two examples because many texts in the sample were too short for comparative linguistic analysis.

## Text 8: Fundamental, low-level (aggregated total score: 0.30)

> Der Standort sollte{MOD.DEONT}{IRR} die energieintensive Produktion ermöglichen, [indem{CONJ.MEANS} der Anschluss an das vorherrschende Stromnetz vorher sichergestellt wird.] Zudem sollte{MOD.DEONT}{IRR} er gut angeschlossen sein an die, [da{CONJ.EXPL} die Sondermaschinen unter besonderen Bedigungen transportiert werden müssen{MOD.DEONT/OTHER}.] Einfachere Transportwege verringern das Risiko von Verschmutzung und Beschädigung der sterilen Geräte. Ein stätisches oder gar industrielles Umfeld wären{IRR} daher{CONJ.ADV.EXPL} Ideal. Es sollte{MOD.DEONT}{IRR} sich zudem um einen Steril-Standort handeln, [da{CONJ.EXPL} die Behördenauflagen für solche Produktionen deutlich umfangreicher sind als für sonstige Produktionen.] Zudem sollte{MOD.DEONT}{IRR} der Standort gro genug und mit genügend Laboren ausgestattet sein, [um{CONJ.PURP1} alle Spezialist:innenn und ihr sensibles Equipment unterzubringen.] Transport von Organen muss{MOD.DEONT} vollständig steril ablaufen und demnach müssen{MOD.DEONT} alle Räume regelmäig steril gehalten werden.
>
> The location should facilitate energy-intensive production by ensuring a connection to the existing power grid in advance. In addition, it should be well connected to these [here, the original is unclear, cf. the analysis below, W.B. et al.], as the specialized machinery must be transported under specific conditions. Simpler transport routes reduce the risk of contamination and damage to the sterile equipment. An urban or even industrial environment would therefore be ideal. The location should also be a sterile site, as regulatory requirements for such production [processes][12] are significantly more extensive than for other types of production [processes]. In addition, the location should be large enough and equipped with sufficient laboratories to accommodate all specialists and their sensitive equipment. The transport of organs must be completely sterile, and therefore all rooms must be kept sterile regularly.

Text 8 contains five instances of conjunctions: *da* ‘because’ (two instances), *indem* ‘by …ing’, *daher* ‘therefore’ and *um zu* ‘in order to’, and eight instances of clause-internal markers: *sollte* ‘should’ (four instances), *müssen* ‘must’ (three instances) and the irrealis form *wären* ‘would be’ of the copula verb *sein* ‘to be’).

Despite the relatively high frequency of these markers, the additional coherence they create is mostly localized in the sense that in each case only two statements are connected, together forming a textual unit which is then followed by the next one. Thus, the first clause starts with a recommendation marked by *sollte* ‘should’ followed by a subordinated clause which denotes the means by which this recommendation is to be realized. The next two clauses have a similar structure. The main clause again contains a recommendation expressed by *sollte* ‘should’. The following clause provides an explanation for this, the necessity of which is additionally expressed by the modal verb *müssen* ‘must’. The next sentence (‘Simpler transport routes…’) does not carry any of the markers discussed in this paper but the following sentence is linked to it by an adverbial explanation clause (*daher* ‘therefore’), combined with an irrealis marker (*wären* ‘would be’). This pattern continues in broadly the same fashion. Only the last sentence, in which two coordinated sentences are both marked by the deontic modal verb *müssen* ‘must’ is different, but its grammar does not create any coherence with the preceding argument.

[12] This addition is ours (W. B. et al.).

**Text 9: Transdisciplinary, low-level (aggregated total score: 0.38)**

> [Um{CONJ.PURP1} die Arbeiter dazu zu ermutigen in einem anderen Bundesland zu ziehen,] sollte{MOD.DEONT}{IRR} man sich ein Ort aussuchen der ansprechend ist. Es sollten{MOD.DEONT}{IRR} Einkaufsmöglichkeiten bestehen zum shoppen. Auch sollten{MOD.DEONT}{IRR} in der gegend Freizeitmöglichkeiten bestehen wie Cafes, Restaurants und Kinos. Zudem sollte{MOD.DEONT}{IRR} dieser Ort Ordnung und Vielfalt besitzten, [damit{CONJ.PURP2} sich die Arbeiter wohl fühlen.] [https …]
>
> To encourage workers to move to another state, one should choose a place that is appealing. There should be shopping opportunities. The area should also offer recreational options such as cafes, restaurants, and movie theaters. In addition, this place should be well-organized and offer diversity so that workers feel comfortable there.

Text 9 has only two conjunctions marking a purpose relation (*um zu* ‘in order to’) and a consecutive relation (*damit* ‘so that’). The verb form *sollte* ‘should’ in its deontic modal function is used four times.

Due to its shortness, text 9 is an example of a text that could only be compared to a limited extent with the others (see the more detailed discussions of the previous examples). This particular text, however, is reminiscent of text 7, in which the lack of coherence was due to the repetitive use of the same modal markers. Similarly, in text 9, the same modal form *sollte* ‘should’ is used, without further distinctions. It marks each clause containing an argument, sometimes in combination with a conjunction. However, in contrast to the parallel use of modals for introducing subtopics and then further elaborating on them in text 3, here the sentences containing the same modal marker are simply juxtaposed without adding any grammatical coherence between them.

*Summary:* The two examples essentially demonstrate the same phenomena observed in the case of texts scored mid-level, but in a more pronounced way. Text 8 is another example of the limited integration of markers into argumentative patterns, while text 9 illustrates again the extensive use of the same modal marker without distinction and its effect on the overall quality of argument.

## *4.4 Overall summary*

The qualitative analysis presented in this section suggests that grammatical features may be indicators of students’ performance in Critical Online Reasoning as represented by the scoring results of written responses in domain-specific tasks in economics. Two main strategies of feature usage can be observed from the above analysis, both of which show that the frequency of features alone cannot be taken as an indicator of the quality of argumentative writing as represented by the rating scores. The two strategies can be summarized as follows.

(i) Texts belonging to the group with high-level scores tend to have higher frequencies of different markers, irrespective of whether they are clause-internal or clause-external. In particular, responses such as text 7 (mid-level score) with its repetitive use of the same grammatical marker are very uncommon in the highly scored responses.

(ii) Higher scores are associated with a pattern that integrates clause-external and clause-internal grammatical markers to create argumentative coherence. While the clause-external conjunctions explicitly establish semantic relations between the information provided by individual clauses, the markers of modality, irrealis/mood and evidentiality indicate the status of that clause-internal information in terms of truth/necessity, hypotheticality and the underlying source of information. In the case of highly scored texts, the patterns are more prominent, while also showing hierarchically deeper syntactic layering. Texts with mid-level scoring mostly use smaller patterns typically consisting of at most two clauses linked together (with one exception in text 7). Often, these less complex patterns are simply juxtaposed without any explicit indication of how they relate to one another.

The qualitative analysis also showed that argumentative coherence can be achieved by using lexical means, either by selecting lexical items implying specific semantic relations among each other or by using lexical items whose semantics partially include (and sometimes reinforce) the meaning of the grammatical markers. Employing this strategy does not preclude the integration of grammatical markers as well, as was observed in the context of bipartite conjunctions for comparing different perspectives.

## 5. Quantitative correlation analysis

The quantitative analysis evaluated 100 annotated responses (out of a total of 205 in the 1st measurement phase) from the task “Start-up” in economics based on Pearson ($r$) and Spearman ($\rho$) correlation tests (Pearson, 1895; Spearman, 1904). It checked for whether the frequency of each linguistic feature correlates with the raters’ scores. It calculated correlations between the scoring of students’ responses by independent raters from economics and the occurrence of the linguistic features presented in Section 2.3 in two steps. In the first step, it checked correlations between the scoring for Criterion 3 ($C_3$: “Coherence of economic argumentation”) and the presence of linguistic features. In the second step, it evaluated potential correlations between the overall score, i.e. the mean of all raters’ normalized ratings across the criteria rated for the task type ($C_1$ – $C_{11}$) and the presence of linguistic features. The correlations were calculated separately for the three task types of fundamental, practical and transdisciplinary.

The first three Tables (Tables 2–4) show the results only for Criterion 3. Starting out from nominally significant (uncorrected) $p$ values lower/equal to 0.1, only 4 of 26 features reach $p \leq .10$ in the Pearson test, which is about the number expected by chance (2.6) and there are no significant correlations in the Spearman test for Fundamental (Table 2) but there is an increasing number of significant correlations in the case of the practical task type (7 features in Pearson and 8 features in Spearman; cf. Table 3).

In the case of transdisciplinary (Table 4), the number of significant correlations between features and scoring is lower (3 features in Pearson, 5 features in Spearman, including the negative correlations of COND.BISCUIT and HYP.RLS). It is remarkable that the feature of [CONJ.ADVRS] shows up in practical and transdisciplinary. Features of this type are used for explicitly weighing different arguments. Given that this skill was explicitly asked for in the tasks of practical and transdisciplinary (but not in fundamental), the prominence of [CONJ.ADVRS] could be motivated by the two tasks.

Table 2: Spearman and Pearson correlations between criterion 3 and linguistic features: Fundamental (N = 33 texts)

| | | | Pearson | | Spearman | |
|---|---:|---:|---:|---:|---:|---:|
| Feature | Occurrences | Texts | $r$ | $p$ | $\rho$ | $p$ |
| MOD.EPIST/OTHER | 15 | 10 | 0.380 | **0.029** | 0.257 | 0.149 |
| CONJ.BIPART | 9 | 7 | 0.314 | **0.075** | 0.223 | 0.212 |
| \IRR | 12 | 8 | 0.308 | **0.082** | 0.269 | 0.130 |
| MOD.EPIST | 12 | 7 | 0.291 | **0.100** | 0.276 | 0.120 |
| CONJ.MEANS | 2 | 2 | −0.185 | 0.303 | −0.197 | 0.273 |
| CONJ.TEMP | 1 | 1 | 0.180 | 0.315 | 0.217 | 0.225 |
| CONJ.REASON | 5 | 2 | 0.179 | 0.318 | 0.072 | 0.689 |
| EVID.INDIR | 1 | 1 | −0.173 | 0.336 | −0.217 | 0.225 |
| CONJ.EXPL | 30 | 18 | −0.140 | 0.438 | −0.203 | 0.258 |
| CONJ.ADV.CONCESS | 2 | 2 | 0.120 | 0.507 | 0.115 | 0.523 |
| CONJ.PURP1 | 29 | 16 | 0.119 | 0.509 | 0.077 | 0.670 |
| MOD.OTHER | 31 | 15 | 0.111 | 0.537 | 0.125 | 0.489 |
| HYP.RLS | 7 | 5 | −0.095 | 0.599 | −0.190 | 0.290 |
| COND/TEMP | 1 | 1 | −0.085 | 0.640 | −0.151 | 0.402 |
| IRR | 52 | 23 | 0.074 | 0.684 | 0.014 | 0.937 |
| MOD.DEONT/OTHER | 2 | 2 | −0.071 | 0.695 | −0.041 | 0.822 |
| MOD.DEONT | 63 | 22 | 0.069 | 0.703 | 0.056 | 0.756 |
| CONJ.WH.EXPL | 4 | 4 | 0.054 | 0.764 | 0.055 | 0.763 |
| CONJ.ADVRS | 6 | 4 | 0.037 | 0.840 | 0.020 | 0.914 |
| IMPRS1 | 26 | 10 | 0.033 | 0.854 | −0.001 | 0.996 |
| CONJ.ADV.EXPL | 8 | 7 | 0.029 | 0.874 | −0.048 | 0.790 |
| CONJ.ADV.ADVRS | 12 | 7 | −0.018 | 0.921 | −0.009 | 0.960 |
| COND | 7 | 6 | −0.012 | 0.948 | −0.073 | 0.686 |
| CONJ.PURP2 | 6 | 3 | −0.007 | 0.970 | −0.058 | 0.750 |
| CONJ.ADV.MEANS | 2 | 2 | 0.005 | 0.976 | −0.041 | 0.822 |
| CONJ.CAUSE | 2 | 2 | 0.005 | 0.976 | −0.014 | 0.940 |

*Note.* Occurrences = total number of tags in the texts of this task type; Texts = number of texts containing the tag. Rows are sorted by absolute Pearson $r$. $p$ values are two-sided and uncorrected for multiple testing; bold marks $p \leq .10$.

Table 3: Spearman and Pearson correlations between criterion 3 and linguistic features: Practical (N = 34 texts)

| | | | Pearson | | Spearman | |
|---|---:|---:|---:|---:|---:|---:|
| Feature | Occurrences | Texts | $r$ | $p$ | $\rho$ | $p$ |
| CONJ.CAUSE | 3 | 3 | −0.393 | **0.022** | −0.385 | **0.024** |
| CONJ.ADV.EXPL | 10 | 9 | 0.352 | **0.041** | 0.356 | **0.039** |
| COND.BISCUIT | 1 | 1 | 0.345 | **0.046** | 0.297 | **0.089** |
| CONJ.ADVRS | 2 | 2 | 0.333 | **0.054** | 0.348 | **0.043** |
| MOD.OTHER | 24 | 14 | −0.307 | **0.078** | −0.297 | **0.088** |
| HYP.RLS | 12 | 9 | 0.305 | **0.079** | 0.437 | **0.010** |
| MOD.EPIST | 22 | 13 | 0.290 | **0.096** | 0.348 | **0.044** |
| CONJ.WH.MEANS | 2 | 2 | 0.279 | 0.110 | 0.297 | **0.088** |
| CONJ.ADV.CONCESS | 4 | 3 | 0.256 | 0.144 | 0.171 | 0.333 |
| CONJ.EXPL | 36 | 20 | −0.237 | 0.178 | −0.238 | 0.175 |
| CONJ.ADV.REASON | 1 | 1 | −0.220 | 0.212 | −0.234 | 0.184 |
| CONJ.INV | 3 | 3 | 0.212 | 0.228 | 0.219 | 0.212 |
| CONJ.PURP1 | 30 | 19 | −0.206 | 0.242 | −0.183 | 0.300 |
| MOD.EPIST/OTHER | 28 | 16 | 0.205 | 0.245 | 0.236 | 0.180 |
| COND.INV.BISCUIT | 4 | 4 | 0.162 | 0.359 | 0.179 | 0.311 |
| MOD.DEONT | 47 | 23 | 0.162 | 0.361 | 0.205 | 0.244 |
| COND/TEMP | 1 | 1 | 0.156 | 0.377 | 0.171 | 0.334 |
| \IRR | 22 | 13 | 0.133 | 0.452 | 0.199 | 0.258 |
| CONJ.WH.REASON | 1 | 1 | 0.119 | 0.503 | 0.108 | 0.544 |
| CONJ.MEANS | 2 | 2 | 0.117 | 0.511 | 0.135 | 0.445 |
| CONJ.WH.EXPL | 2 | 2 | 0.117 | 0.511 | 0.135 | 0.445 |
| IRR | 62 | 28 | 0.110 | 0.535 | 0.126 | 0.477 |
| CONJ.ADV.ADVRS | 24 | 16 | 0.088 | 0.619 | 0.147 | 0.408 |
| EVID.INDIR | 5 | 3 | 0.088 | 0.622 | 0.087 | 0.624 |
| CONJ.ADV.MEANS | 3 | 2 | −0.043 | 0.809 | −0.074 | 0.676 |
| IMPRS1 | 38 | 15 | −0.026 | 0.884 | 0.022 | 0.901 |
| COND | 5 | 5 | 0.025 | 0.888 | 0.043 | 0.810 |
| CONJ.BIPART | 5 | 5 | 0.014 | 0.936 | 0.013 | 0.942 |
| CONDCONCESS | 3 | 2 | −0.006 | 0.975 | 0.086 | 0.630 |

*Note.* Occurrences = total number of tags in the texts of this task type; Texts = number of texts containing the tag. Rows are sorted by absolute Pearson $r$. $p$ values are two-sided and uncorrected for multiple testing; bold marks $p \leq .10$.

Table 4: Spearman and Pearson correlations between criterion 3 and linguistic features: Transdisciplinary (N = 33 texts)

| | | | Pearson | | Spearman | |
|---|---:|---:|---:|---:|---:|---:|
| Feature | Occurrences | Texts | $r$ | $p$ | $\rho$ | $p$ |
| CONJ.TEMP | 3 | 3 | 0.435 | **0.011** | 0.447 | **0.009** |
| CONJ.ADVRS | 4 | 4 | 0.369 | **0.034** | 0.364 | **0.037** |
| MOD.DEONT | 70 | 25 | 0.362 | **0.038** | 0.412 | **0.017** |
| COND.BISCUIT | 5 | 4 | −0.283 | 0.110 | −0.321 | **0.069** |
| LITOTES | 1 | 1 | 0.268 | 0.132 | 0.272 | 0.126 |
| HYP.RLS | 15 | 11 | −0.266 | 0.134 | −0.302 | **0.088** |
| CONJ.PURP2 | 2 | 2 | 0.226 | 0.205 | 0.242 | 0.174 |
| CONJ.INV | 2 | 2 | 0.226 | 0.205 | 0.242 | 0.174 |
| IRR | 39 | 19 | 0.199 | 0.266 | 0.244 | 0.171 |
| CONJ.PURP1 | 35 | 22 | 0.199 | 0.267 | 0.184 | 0.307 |
| CONJ.ADV.ADVRS | 14 | 9 | 0.190 | 0.290 | 0.111 | 0.538 |
| COND/TEMP | 1 | 1 | −0.173 | 0.336 | −0.197 | 0.272 |
| CONDCONCESS | 1 | 1 | −0.149 | 0.409 | −0.169 | 0.348 |
| MOD.EPIST/OTHER | 8 | 7 | 0.148 | 0.410 | 0.228 | 0.202 |
| COND.BICOND | 2 | 2 | −0.143 | 0.427 | −0.128 | 0.478 |
| CONJ.REASON | 1 | 1 | 0.121 | 0.503 | 0.150 | 0.405 |
| CONJ.ADV.EXPL | 9 | 9 | 0.119 | 0.510 | 0.069 | 0.705 |
| \IRR | 7 | 5 | 0.106 | 0.558 | 0.139 | 0.440 |
| IMPRS1 | 22 | 11 | −0.097 | 0.591 | −0.111 | 0.537 |
| CONJ.BIPART | 11 | 7 | 0.082 | 0.651 | 0.095 | 0.600 |
| COND | 6 | 5 | 0.070 | 0.700 | 0.135 | 0.453 |
| MOD.EPIST | 6 | 6 | 0.052 | 0.773 | 0.021 | 0.908 |
| CONJ.CAUSE | 1 | 1 | 0.047 | 0.794 | 0.066 | 0.717 |
| CONJ.WH.MEANS | 1 | 1 | 0.047 | 0.794 | 0.066 | 0.717 |
| EVID.INDIR | 2 | 1 | 0.047 | 0.794 | 0.066 | 0.717 |
| MOD.OTHER | 27 | 15 | −0.035 | 0.846 | −0.155 | 0.390 |
| COND.INV.BISCUIT | 1 | 1 | −0.026 | 0.885 | −0.056 | 0.756 |
| CONJ.EXPL | 19 | 15 | 0.006 | 0.975 | −0.031 | 0.865 |

*Note.* Occurrences = total number of tags in the texts of this task type; Texts = number of texts containing the tag. Rows are sorted by absolute Pearson $r$. $p$ values are two-sided and uncorrected for multiple testing; bold marks $p \leq .10$.

The next three Tables (Tab. 5 – 7) show the correlations between the overall score and the presence of linguistic features. The three Tables show a similar picture with most features showing significant correlations to scoring being found in practical. In more detail, there is only one feature showing values $p \leq .10$ for fundamental (Table 5), while there are 7 features in Pearson and 8 features in Spearman for practical (Table 6). Notably, the three strongest correlations with the overall score in the practical task type are negative (CONJ.CAUSE, CONJ.EXPL, MOD.OTHER; Table 6). The number of significant features for transdisciplinary is lower than in the analysis exclusively based on criterion 3 (Table 4). It is 2 in Pearson and 1 in Spearman (Table 7).

Table 5: Spearman and Pearson correlations between the overall score and linguistic features: Fundamental (N = 33 texts)

| | | | Pearson | | Spearman | |
|---|---:|---:|---:|---:|---:|---:|
| Feature | Occurrences | Texts | $r$ | $p$ | $\rho$ | $p$ |
| MOD.EPIST/OTHER | 15 | 10 | 0.301 | **0.089** | 0.310 | **0.079** |
| CONJ.MEANS | 2 | 2 | −0.247 | 0.165 | −0.227 | 0.204 |
| CONJ.EXPL | 30 | 18 | −0.171 | 0.340 | −0.289 | 0.102 |
| CONJ.TEMP | 1 | 1 | 0.165 | 0.360 | 0.204 | 0.254 |
| COND/TEMP | 1 | 1 | −0.158 | 0.379 | −0.186 | 0.301 |
| \IRR | 12 | 8 | 0.158 | 0.380 | 0.093 | 0.607 |
| CONJ.ADV.CONCESS | 2 | 2 | 0.157 | 0.384 | 0.120 | 0.506 |
| HYP.RLS | 7 | 5 | −0.153 | 0.397 | −0.185 | 0.302 |
| COND | 7 | 6 | −0.140 | 0.437 | −0.206 | 0.249 |
| CONJ.BIPART | 9 | 7 | 0.130 | 0.471 | 0.043 | 0.811 |
| MOD.EPIST | 12 | 7 | 0.102 | 0.574 | 0.058 | 0.750 |
| CONJ.PURP2 | 6 | 3 | −0.094 | 0.602 | −0.218 | 0.222 |
| CONJ.ADVRS | 6 | 4 | 0.094 | 0.603 | −0.003 | 0.986 |
| CONJ.ADV.EXPL | 8 | 7 | 0.081 | 0.652 | −0.011 | 0.950 |
| CONJ.CAUSE | 2 | 2 | 0.079 | 0.660 | 0.053 | 0.768 |
| CONJ.REASON | 5 | 2 | 0.063 | 0.729 | 0.036 | 0.841 |
| MOD.DEONT/OTHER | 2 | 2 | −0.058 | 0.750 | 0.013 | 0.941 |
| CONJ.WH.EXPL | 4 | 4 | 0.038 | 0.835 | −0.010 | 0.957 |
| CONJ.ADV.MEANS | 2 | 2 | −0.027 | 0.880 | −0.067 | 0.712 |
| MOD.DEONT | 63 | 22 | −0.027 | 0.880 | −0.027 | 0.882 |
| CONJ.PURP1 | 29 | 16 | 0.025 | 0.889 | −0.047 | 0.794 |
| IMPRS1 | 26 | 10 | 0.025 | 0.890 | −0.095 | 0.599 |
| MOD.OTHER | 31 | 15 | −0.020 | 0.914 | −0.134 | 0.456 |
| CONJ.ADV.ADVRS | 12 | 7 | −0.016 | 0.931 | −0.083 | 0.645 |
| EVID.INDIR | 1 | 1 | 0.004 | 0.981 | −0.056 | 0.758 |
| IRR | 52 | 23 | −0.003 | 0.987 | −0.045 | 0.802 |

*Note.* Occurrences = total number of tags in the texts of this task type; Texts = number of texts containing the tag. Rows are sorted by absolute Pearson $r$. $p$ values are two-sided and uncorrected for multiple testing; bold marks $p \leq .10$.

Table 6: Spearman and Pearson correlations between the overall score and linguistic features: Practical (N = 34 texts)

| | | | Pearson | | Spearman | |
|---|---:|---:|---:|---:|---:|---:|
| Feature | Occurrences | Texts | $r$ | $p$ | $\rho$ | $p$ |
| CONJ.CAUSE | 3 | 3 | −0.485 | **0.004** | −0.417 | **0.014** |
| CONJ.EXPL | 36 | 20 | −0.426 | **0.012** | −0.434 | **0.010** |
| MOD.OTHER | 24 | 14 | −0.399 | **0.019** | −0.394 | **0.021** |
| CONJ.ADV.EXPL | 10 | 9 | 0.397 | **0.020** | 0.359 | **0.037** |
| CONJ.MEANS | 2 | 2 | 0.331 | **0.056** | 0.344 | **0.046** |
| MOD.EPIST/OTHER | 28 | 16 | 0.296 | **0.089** | 0.287 | **0.099** |
| CONJ.WH.MEANS | 2 | 2 | 0.291 | **0.095** | 0.306 | **0.079** |
| COND.BISCUIT | 1 | 1 | 0.284 | 0.103 | 0.293 | **0.093** |
| CONJ.ADV.CONCESS | 4 | 3 | 0.280 | 0.109 | 0.236 | 0.180 |
| CONJ.ADVRS | 2 | 2 | 0.253 | 0.150 | 0.280 | 0.108 |
| CONJ.WH.REASON | 1 | 1 | 0.224 | 0.202 | 0.257 | 0.142 |
| CONJ.ADV.REASON | 1 | 1 | −0.216 | 0.220 | −0.240 | 0.172 |
| CONJ.WH.EXPL | 2 | 2 | 0.213 | 0.227 | 0.204 | 0.248 |
| CONJ.PURP1 | 30 | 19 | −0.205 | 0.245 | −0.169 | 0.341 |
| CONJ.INV | 3 | 3 | 0.204 | 0.247 | 0.206 | 0.242 |
| HYP.RLS | 12 | 9 | 0.200 | 0.256 | 0.188 | 0.287 |
| MOD.EPIST | 22 | 13 | 0.165 | 0.350 | 0.118 | 0.508 |
| EVID.INDIR | 5 | 3 | 0.155 | 0.382 | 0.116 | 0.515 |
| CONJ.ADV.MEANS | 3 | 2 | 0.118 | 0.505 | 0.033 | 0.852 |
| IMPRS1 | 38 | 15 | −0.096 | 0.588 | −0.122 | 0.490 |
| COND.INV.BISCUIT | 4 | 4 | 0.094 | 0.597 | 0.112 | 0.530 |
| MOD.DEONT | 47 | 23 | −0.094 | 0.597 | −0.029 | 0.873 |
| CONDCONCESS | 3 | 2 | 0.091 | 0.607 | 0.079 | 0.657 |
| CONJ.ADV.ADVRS | 24 | 16 | 0.081 | 0.647 | 0.166 | 0.349 |
| COND | 5 | 5 | 0.068 | 0.704 | 0.063 | 0.721 |
| CONJ.BIPART | 5 | 5 | −0.053 | 0.768 | −0.072 | 0.686 |
| IRR | 62 | 28 | 0.041 | 0.816 | 0.036 | 0.838 |
| \IRR | 22 | 13 | 0.039 | 0.828 | −0.025 | 0.889 |
| COND/TEMP | 1 | 1 | 0.028 | 0.876 | 0.027 | 0.881 |

*Note.* Occurrences = total number of tags in the texts of this task type; Texts = number of texts containing the tag. Rows are sorted by absolute Pearson $r$. $p$ values are two-sided and uncorrected for multiple testing; bold marks $p \leq .10$.

Table 7: Spearman and Pearson correlations between the overall score and linguistic features: Transdisciplinary (N = 33 texts)

| | | | Pearson | | Spearman | |
|---|---:|---:|---:|---:|---:|---:|
| Feature | Occurrences | Texts | $r$ | $p$ | $\rho$ | $p$ |
| CONJ.TEMP | 3 | 3 | 0.319 | **0.070** | 0.376 | **0.031** |
| CONJ.ADV.ADVRS | 14 | 9 | 0.300 | **0.090** | 0.285 | 0.108 |
| HYP.RLS | 15 | 11 | −0.228 | 0.201 | −0.172 | 0.339 |
| COND.BICOND | 2 | 2 | −0.209 | 0.243 | −0.213 | 0.233 |
| CONJ.WH.MEANS | 1 | 1 | 0.208 | 0.244 | 0.260 | 0.144 |
| EVID.INDIR | 2 | 1 | 0.208 | 0.244 | 0.260 | 0.144 |
| CONDCONCESS | 1 | 1 | −0.203 | 0.257 | −0.204 | 0.254 |
| CONJ.ADVRS | 4 | 4 | 0.183 | 0.308 | 0.215 | 0.231 |
| CONJ.ADV.EXPL | 9 | 9 | 0.168 | 0.350 | 0.157 | 0.382 |
| CONJ.PURP1 | 35 | 22 | 0.159 | 0.378 | 0.163 | 0.364 |
| CONJ.BIPART | 11 | 7 | 0.158 | 0.381 | 0.121 | 0.501 |
| COND.BISCUIT | 5 | 4 | −0.156 | 0.386 | −0.100 | 0.579 |
| COND/TEMP | 1 | 1 | −0.118 | 0.512 | −0.167 | 0.353 |
| CONJ.REASON | 1 | 1 | 0.110 | 0.540 | 0.149 | 0.409 |
| COND.INV.BISCUIT | 1 | 1 | 0.108 | 0.551 | 0.130 | 0.471 |
| CONJ.INV | 2 | 2 | 0.102 | 0.572 | 0.080 | 0.658 |
| LITOTES | 1 | 1 | 0.093 | 0.608 | 0.093 | 0.607 |
| COND | 6 | 5 | −0.070 | 0.699 | −0.075 | 0.679 |
| MOD.DEONT | 70 | 25 | −0.059 | 0.744 | −0.025 | 0.888 |
| MOD.EPIST | 6 | 6 | 0.048 | 0.790 | 0.000 | 1.000 |
| IRR | 39 | 19 | −0.025 | 0.892 | 0.036 | 0.843 |
| MOD.EPIST/OTHER | 8 | 7 | 0.023 | 0.901 | 0.080 | 0.659 |
| CONJ.PURP2 | 2 | 2 | −0.022 | 0.902 | −0.093 | 0.605 |
| CONJ.EXPL | 19 | 15 | 0.021 | 0.907 | −0.049 | 0.787 |
| \IRR | 7 | 5 | 0.019 | 0.918 | 0.034 | 0.852 |
| CONJ.CAUSE | 1 | 1 | 0.018 | 0.920 | −0.037 | 0.837 |
| IMPRS1 | 22 | 11 | 0.012 | 0.946 | 0.093 | 0.607 |
| MOD.OTHER | 27 | 15 | 0.001 | 0.994 | −0.084 | 0.642 |

*Note.* Occurrences = total number of tags in the texts of this task type; Texts = number of texts containing the tag. Rows are sorted by absolute Pearson $r$. $p$ values are two-sided and uncorrected for multiple testing; bold marks $p \leq .10$.

Comparing the results on criterion 3 alone (Tables 2–4) and the overall score (Tables 5–7), it is notable that in the combinations with a somewhat larger number of significant features (>5), in the case of practical (Tables 3 and 6), the significant features combine conjunctions and markers of modality and hypotheticality. This result shows a certain similarity to the observed patterns of feature usage in terms of the differences in the patterns of use of clause-external vs. clause-internal features in the qualitative analysis (Section 4).

Combining the linear vs. rank correlations in a two-dimensional plot shows that, among the features with $|r| \geq .30$ (the selection criterion for the plots), positive correlations cluster in the upper right and negative ones (CONJ.CAUSE and MOD.OTHER, and for the overall score also CONJ.EXPL, all for the practical task type) in the lower left in the correlation with criterion 3 alone (Figure 1) and with the overall score (Figure 2).

Figure 1: Linear vs. rank correlations for criterion 3 alone. Only features with $|r| \geq .30$ are shown; point size indicates the number of texts containing the feature.

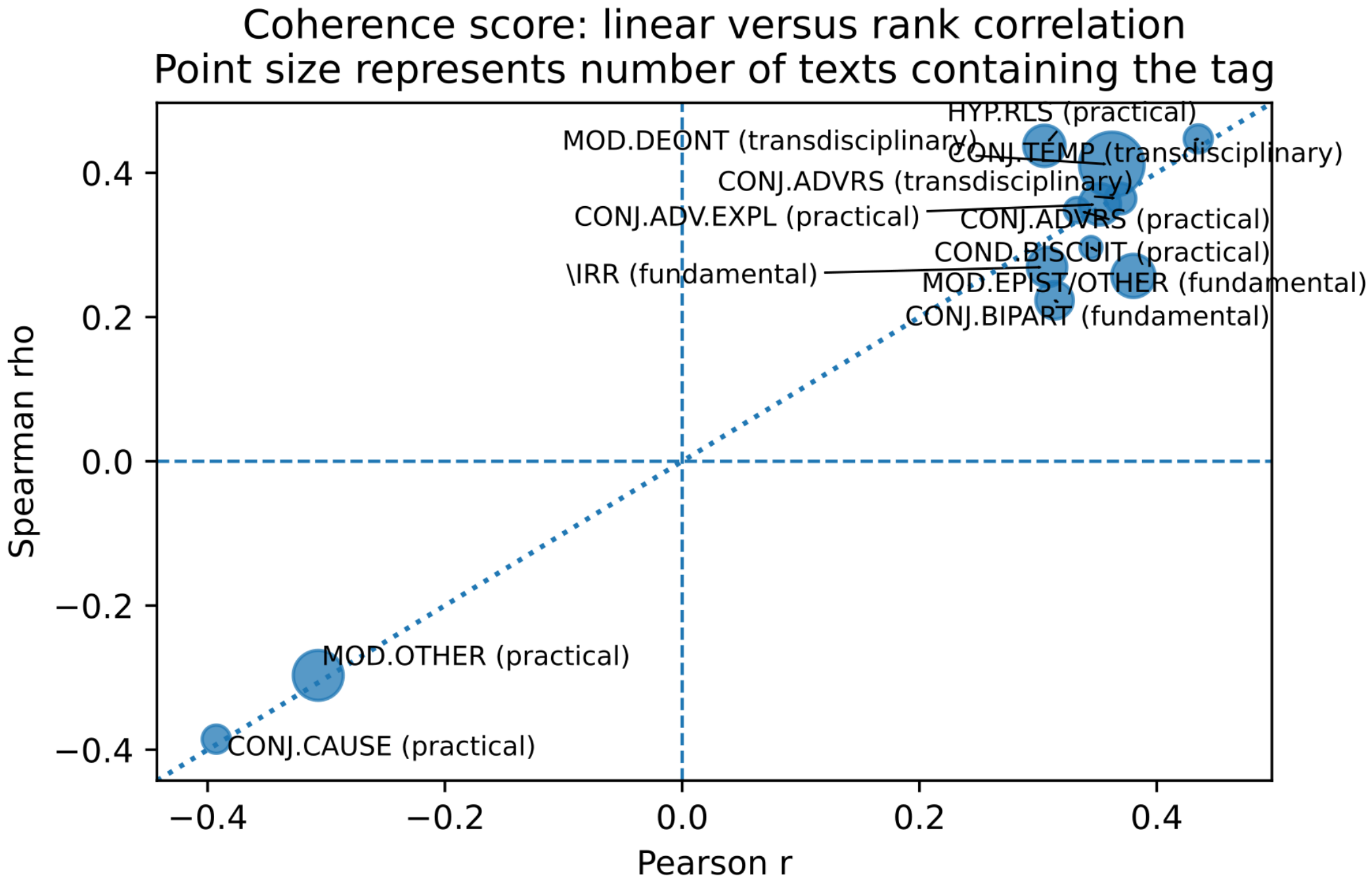

Figure 2: Linear vs. rank correlations for the overall score. Only features with $|r| \geq .30$ are shown; point size indicates the number of texts containing the feature.

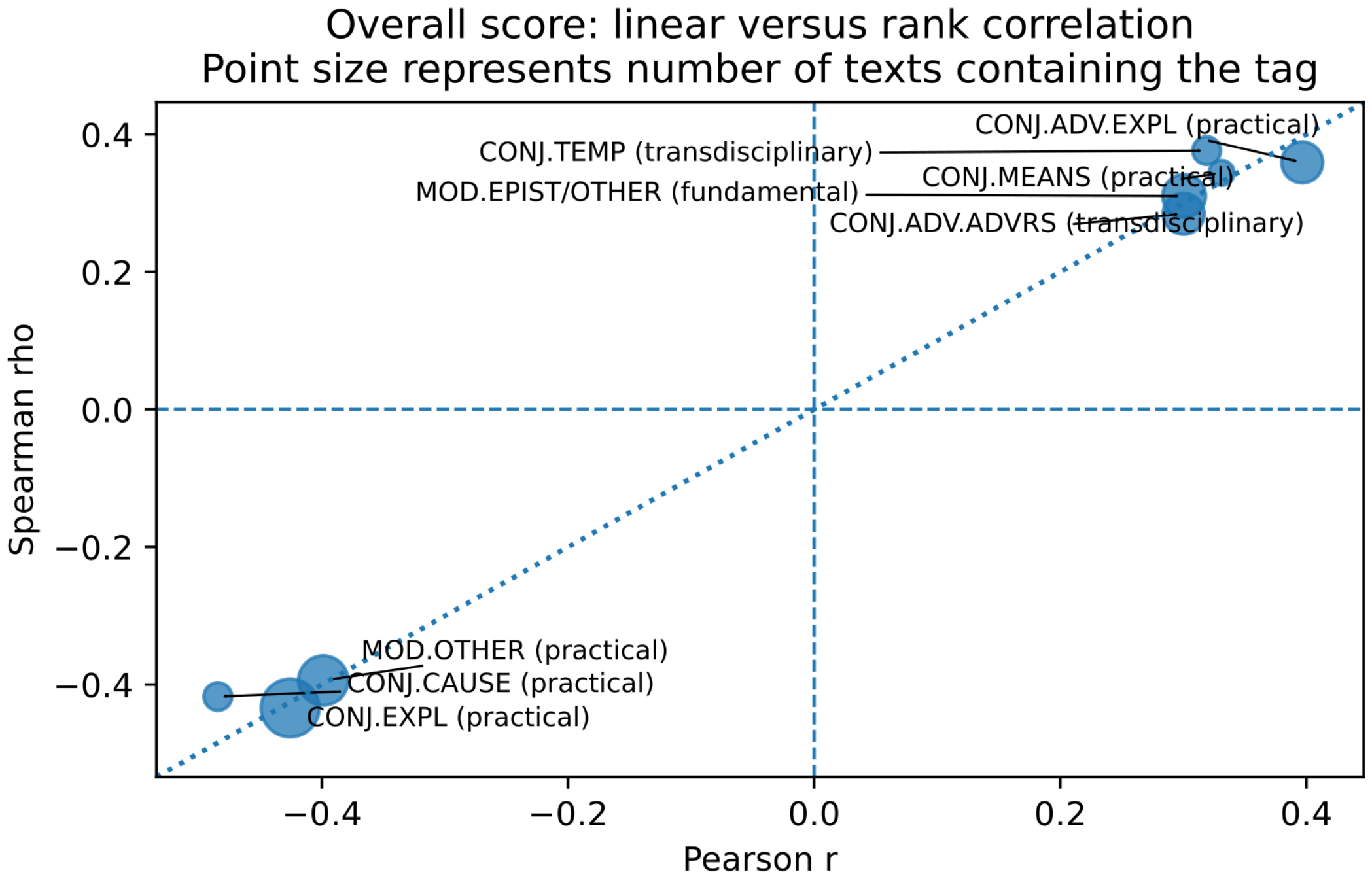

Comparing the results in Figures 1 and 2 with the online reasoning skills required by students and the qualitative modeling in Section 4, three observations are particularly noteworthy:

First, criterion $C_3$ (Coherence of economic argumentation, cf. Section 3.2) as it is approximated in Figure 1 is directly related to Critical Online Reasoning in terms of assessing the credibility of statements and combining them adequately into a written task response using language with its grammatical properties. Contrastively, the overall score in Figure 2 averages all criteria rated for a task type (8 to 10 of the eleven, cf. Section 3.2), including many criteria which are only indirectly related to the linguistic construction of a task response (e.g. $C_1$: Was the task taken seriously?; $C_2$: Number of comprehensible arguments; $C_7$: Number of sources with traceable references; etc.). This may explain the lower number of clustering features in Figure 2 compared to those clustering in Figure 1.

Second, the features in both clusters of Figure 1 combine clause-external features (CONJ.ADV.EXPL, CONJ.ADVRS, CONJ.BIPART, CONJ.TEMP, COND.BISCUIT for the upper right cluster; CONJ.CAUSE for the lower left cluster) and clause-internal features (HYP.RLS, \IRR, MOD.EPIST/OTHER MOD.DEONT for the upper right cluster; MOD.OTHER for the lower left cluster). Although there is only partial overlap between the significant features for criterion 3 discussed above, this observation aligns again with the qualitative analysis in Section 4 on how patterns of coherent argumentation are linguistically constructed.

Third, the clearest single feature case is MOD.DEONT in the transdisciplinary task type: it correlates with coherence of argumentation ($C_3$) ($r = .36$) but not with the overall score ($r = -.06$), and the difference is significant ($p < .001$). This result is in line with the observation that the written response was integrated within a scenario where the student was tasked with recommending solutions to a specific problem to a superior. Recommendations are a typical context for using deontic modal verbs which express obligation or permission (e.g. *müssen* ‘must’, *sollte* ‘should’). Since the student cannot oblige a superior, weaker forms such as *sollte* ‘should’ are more adequate in the given discourse situation but if the advisor is convinced of an argument, the stronger verb *müssen* ‘must’ may be used as well.

In sum, these findings indicate that even individual linguistic features, if carefully selected, can correlate at least moderately with student performance. The present paper outlines a linguistic meta-model designed precisely for this purpose: identifying highly informative or even predictive features of student performance.

## 6. Conclusion and limitations

The findings of this paper are situated within the broader context of comprehension and text production (Kintsch, 1988), and more specifically within models of multiple text comprehension (Rouet, 2006; Britt et al., 2012; Braasch & Bråten, 2017; List & Alexander, 2019) (cf. Section 2.2). As in a previous study by Mehler et al. (2026), the present study is based on the assumption that a small set of linguistic features in students’ written responses to domain-specific tasks allows predictions on their performance scores. While the previous study included ten features from syntax and semantics, this study is focused solely on semantic features which are directly linked to the skills needed by students in scenarios of Multiple Text Comprehension (Rouet, 2006; Richter & Maier, 2017; Braasch & Bråten, 2017; Rouet et al., 2017; List & Alexander, 2019, among others). The features belong to the three categories of (i) modality which assesses the truth or necessity of a given information, (ii) irrealis/mood and evidentials which are about its reality status and its source, and (iii) conjunctions for establishing semantic relations between individual clauses and for weighing the pros and cons of their content. These markers reflect the skills required for the strategies employed in models of multiple text comprehension, such as those outlined by List and Alexander (2019) and by Nagel et al. (2022), Nagel and Zlatkin-Troitschanskaia (2025) and Zlatkin-Troitschanskaia et al. (2026) on Critical Online Reasoning, in order to assess the truth and credibility of online information (categories (i) and (ii)), and to synthesise or reconcile information from different sources in order to create coherent arguments (category (iii)) (cf. Section 2.2).

In this context, we developed the following hypothesis on semantic features and the scoring of students’ written responses (cf. Section 1):

Hypothesis: The scores assigned to students’ task responses correlate with certain individual grammatical features from three specific semantic domains.

This hypothesis was borne out in the following way:

First, the findings of our quantitative analysis are promising and build on those of Mehler et al. (2026). Although we primarily examined correlations between individual linguistic features and response assessment scores, we identified significant positive and negative correlations that highlight the potential of linguistic modeling for assessing Critical Online Reasoning in higher education.

Second, the clearest significant single case of correlation is the feature of deontic modality (MOD.DEONT). As the semantics of deontic modality concerns degrees of obligation, this is a good fit for the task situation, in which students had to write their texts as recommendations to a superior.

Third, the qualitative analysis additionally provides evidence that the scoring of the task responses in terms of high-level, mid-level and low-level is not primarily a matter of the frequency of these markers. What is more important is the use of a broader variety of markers and patterns that combine conjunctions at the clause-external level (conjunctions) for creating semantic relations between statements and clause-internal meanings (modality, irrealis/mood and evidentiality) for assessing the truth status and the credibility at the clause-internal level of the individual statements. Patterns of this type form a useful strategy to construct an integrated network of coherent argumentation. The observation on the relevance of combinatorial patterns may be further supported by the linear rank correlations in Figures 1 and 2 of the quantitative study. In these figures, the relevant clusterings in the upper right and the lower left always consist of features of both types, clause-external and clause-internal.

In our interpretation, these results are positive, indicating that using specific features with task-related semantics opens a promising perspective for further research. In spite of this, our paper has several limitations which will require further research: First, the text corpus is limited to 100 students’ responses. Second, further analysis requires not only more texts, but also texts from other scenarios, which may require additional features with task-adapted semantics. As a result, we may get different patterns of interaction between features. Third, it was shown in text 4 (Section 4) that lexical means are another strategy for creating argumentative coherence. Therefore, it will be necessary to find out to what extent they are used and to what extent their use is task dependent. The discussion of text 4 also shows that conjunctions are used for comparing different perspectives. This implies that the use of lexical means and the use of semantic markers are not mutually exclusive. Different patterns of combination may again be related to different scenarios, but they may also be associated with the level of education of the participants involved. The participants of our study were 1st year students. More advanced students or professionals may rely more on inferring meaning from the semantics of lexical items and therefore use fewer grammatical markers and, if they use them, they may use them in a different way from less experienced participants. Fourth, as McCarthy et al. (2022) pointed out, written responses are not necessarily directly related to the students’ comprehension skills because the quality of their responses also depends on their writing skills (cf. Section 2.2). This is a very important observation, showing that theoretical modeling also needs to be improved by integrating comprehension and text production. In such a situation, semantic features may fulfil a bridging function, as they contribute to both the comprehension of a text and the coherent expression of critical thinking. Ultimately, this may contribute to the development of a fully interpretable measurement model of Critical Online Reasoning in higher education.

**Acknowledgements**:
The authors would like to express their gratitude to the German Research Foundation (DFG).

**Funding:**
This paper is part of the Research Unit funded by the German Research Foundation (DFG): FOR 5404: “Critical Online Reasoning in Higher Education (CORE)”. Project number: 462702138.

**Disclosure statement:**

The authors declare that the research was conducted in the absence of any commercial or financial relationships that could be construed as a potential conflict of interest.